\documentclass{article}
\usepackage{arxiv}

\usepackage[T1]{fontenc}
\usepackage[utf8]{inputenc}
\usepackage{textcomp}

\usepackage{graphicx}
\usepackage{multirow}
\usepackage{amsmath,amssymb,amsfonts}
\usepackage{amsthm}
\usepackage{mathrsfs}
\usepackage{xcolor}
\usepackage{booktabs}
\usepackage{physics}
\usepackage{microtype}
\usepackage[numbers,sort&compress]{natbib}
\usepackage[hidelinks]{hyperref}

\theoremstyle{plain}
\newtheorem{theorem}{Theorem}
\newtheorem{lemma}[theorem]{Lemma}
\newtheorem{corollary}{Corollary}
\theoremstyle{remark}
\newtheorem{remark}{Remark}
\theoremstyle{definition}
\newtheorem{assumption}{Assumption}

\title{Fisher-Geometric Sharpness, Local SGD Fluctuations, and the Effect of Fisher Diagonalization}
\renewcommand{\shorttitle}{Fisher-geometric sharpness}
\date{}
\author{
  Md Sakir Ahmed\thanks{Corresponding author.} \\
  Department of Electronics and Communication Technology\\
  Gauhati University\\
  Guwahati, Assam, India \\
  \texttt{ahmedsakir717@gmail.com} \\
  \And
  Kumaresh Sarmah \\
  Department of Electronics and Communication Technology\\
  Gauhati University\\
  Guwahati, Assam, India \\
  \texttt{kumaresh@gauhati.ac.in} \\
}

\begin{document}
\maketitle

\begin{abstract}
Our work investigates the impact of replacing the Fisher information matrix with its diagonal on curvature estimation for neural networks. We know that when the Fisher metric is non-degenerate, then the trace and eigenvalues of the Hessian relative to the Fisher metric are invariant under smooth invertible reparametrizations at a stationary point. For a local diffusion approximation of plain stochastic gradient descent, Fisher-proportional noise and commutation of the Hessian and Fisher yield a Gaussian volume factor proportional to $\det(G^{-1}H)^{-1/2}$.  The mass of the basin also depends on the stationary density at the minimum.  We investigate the curvatures at trained MNIST and CIFAR-10 checkpoints. For the architectures studied, the Hessian and model Fisher diagonals coincide on the same inputs wherever activation and pooling decisions are locally fixed. This gives a ground truth for our probe estimates. To understand the impact of the off-diagonal Fisher, we compare the results with both denominators in the Fisher--Krylov subspace and in a Gaussian subspace. For the three CIFAR-10 checkpoints examined, the average mean absolute deviation of the projected generalized eigenvalues from unity is 0.0139 and 161.93 respectively, for the full Fisher and its diagonal, at $k=24$. For the diagonal case, by fitting a scalar to each retained subspace, we can get an in-sample value of 1.196, with an average relative Frobenius error of 0.682. The diagonal-to-full deviation ratio ranges from approximately $11{,}300$ to $12{,}000$ in the Fisher--Krylov subspaceand from 3.37 to 4.13 in Gaussian subspaces. The comparison is therefore highly sensitive to both scaling and subspace.
\end{abstract}


\section{Introduction}\label{sec1}

One of the open problems in the theory of machine learning is to understand why deep neural networks generalize well despite their very high degree of overparameterization. Indeed, even with the same architecture and dataset, different neural networks with low training errors may display very different generalization behavior. One of the popular reasons attributed for the differences is the geometry of the loss landscape, and especially how stochastic gradient descent (SGD) prefers finding flat minima over sharp minima. It is the hypothesis that solutions that lie in flat regions, i.e., those with relatively low curvature, are less sensitive to parameter perturbations and hence generalize better. A number of works have investigated this hypothesis, including the study of the relationship between the batch size, loss curvature, and generalization \cite{keskar2017large} as well as the study of the SGD dynamics with stochastic differential equation (SDE) \cite{li2017stochastic}. However, finding a rigorous connection between the geometry of the loss landscape, the stochastic behavior of the optimization process, and the generalization behavior of the model remains a challenging problem.
Measures of sharpness in the context of neural networks, such as the trace or the maximum eigenvalue of the loss Hessian, are defined using the Euclidean geometry of the parameter space. As such, these measures are not intrinsic to the parameter space, i.e. they are not reparameterization-invariant and can change under reparameterization. This poses a problem, as we know that neural networks have a large number of reparameterizations that preserve the function implemented by the network and hence the prediction behavior of the network \cite{dinh2017sharp}. In such cases, a measure of sharpness based on the Euclidean geometry, i.e., using the Euclidean metric, cannot be viewed as an intrinsic property of the predictive model being trained. This leads to a natural question, "If we can reparametrize a network implementing the same function so that the sharpness changes, then what is an intrinsic notion of flatness that does not depend on the choice of coordinates of the parameter space?". There have been a number of studies to find such reparameterization invariant sharpness measures, as well as study the differential-geometric structure of the parameter space of neural networks \cite{jang2022reparametrization,kristiadi2023geometry}. This brings us to the idea of studying flatness using a metric on the parameter space that is based on the statistical structure of the model and not on an arbitrary Euclidean parameterization of it. Here, information geometry comes into play. Specifically, the Fisher Information Matrix (FIM) induces a Riemannian metric on the parameter space of a regular statistical model. It can be interpreted as a description of the local changes in the predictive distributions of the model. Under certain regularity and non-degeneracy conditions, we can use this to define a notion of curvature, i.e., characterize sharpness, using the geometry of the statistical manifold. With this in mind, we study the sharpness, with respect to the Fisher geometry, of a neural network at a stationary point $\theta^*$ given by
\begin{equation}
\mathcal{S}_R(\theta^*) =
\tr\left(
G(\theta^*)^{-1}
\nabla^2\mathcal{L}(\theta^*)
\right),
\end{equation}
where $G(\theta^*)$ denotes the Fisher Information Matrix and $\nabla^2\mathcal{L}(\theta^*)$ is the Hessian of the training loss. In contrast to the sharpness definition based on the Hessian of the loss in a standard Euclidean geometry, this quantity is invariant under smooth, invertible, function-preserving reparametrizations, as long as the Fisher metric is positive definite and $\nabla^2\mathcal{L}(\theta^*)$ is evaluated at a stationary point of the loss. This provides a natural coordinate-independent way of measuring the sharpness of the loss function around a stationary point, and motivates our investigation.

Once we have given a natural coordinate-independent definition of the sharpness of a minimum with respect to the Fisher geometry, we may ask whether the dynamics of SGD exhibit a preference for minima of certain Fisher geometric sharpness. SGD with mini-batches is a stochastic algorithm in which the gradient estimates exhibit fluctuations that may influence the optimization dynamics and the minima found by the algorithm. Approximating SGD with an SDE allows us to study the effect of these fluctuations in a continuous-time limit, and understand the dynamics of SGD locally around stationary points. Our goal is to understand the relationship between the notion of sharpness with respect to the Fisher geometry and the implicit bias of SGD in a setting in which we make certain assumptions about the loss function and the covariance structure of the noise in the gradient estimates. In our analysis, we make the assumption (which we study empirically) that the covariance of the noise in the gradient estimates is related to the Fisher Information Matrix, and the analysis identifies conditions under which Fisher-relative curvature enters the local volume around a minimum.
 
Although this definition is precise and has a geometric meaning, we run into trouble when trying to compute Fisher-geometric sharpness. Computing the Fisher Information Matrix and its inverse is usually intractable in models with high-dimensional parameter spaces, such as neural networks. To avoid this problem, empirical investigations frequently rely on tractable approximations, including diagonal Fisher estimation, stochastic Hessian-diagonal estimation and numerical damping. While these approximations make the computation of generalized curvature more feasible, they do not necessarily preserve the geometric properties of the original full matrix quantity. In particular, we lose the cross-parameter dependencies when using the diagonal Fisher Information Matrix, and we modify the curvature estimation with numerical damping. Henceforth, we refer to the quantity computed at the checkpoint as the diagonal Fisher estimator and we refer to Fisher-geometric sharpness as the quantity based on the full Fisher information Matrix.

We conducted our experiments with multilayer perceptron and convolutional neural network architectures, trained on the MNIST and CIFAR-10 datasets. We analyze the properties of the sharpness estimates when varying batch size, learning rate, and optimization algorithm. We also study some diagnostics related to the Fisher estimation and the covariance of stochastic gradients numerically. We observe that the behavior of the diagonal Fisher estimator varies across all experimental configurations, and depends on the specific form of the numerical damping. We argue that this might not be a confirmation (or denial) of our theoretical framework, but rather a consequence of the differences between the full and diagonal Fisher information Matrices. So we conduct an additional matrix-free numerical investigation comparing full-Fisher and diagonal-Fisher operators within common low-dimensional subspaces. We study the effects of discarding the off-diagonal elements of the Fisher Information Matrix on some generalized curvature estimates, and how they are affected by the choice of numerical damping and conditioning. We can thus directly test the effect of neglecting the off-diagonal elements on the projected generalized curvature by comparing the full Fisher to its diagonal approximation along the same set of retained directions. The full-dimensional Fisher-geometric trace is not included in the comparison.

\begin{figure}[htbp]
    \centering
    \includegraphics[width=\linewidth]{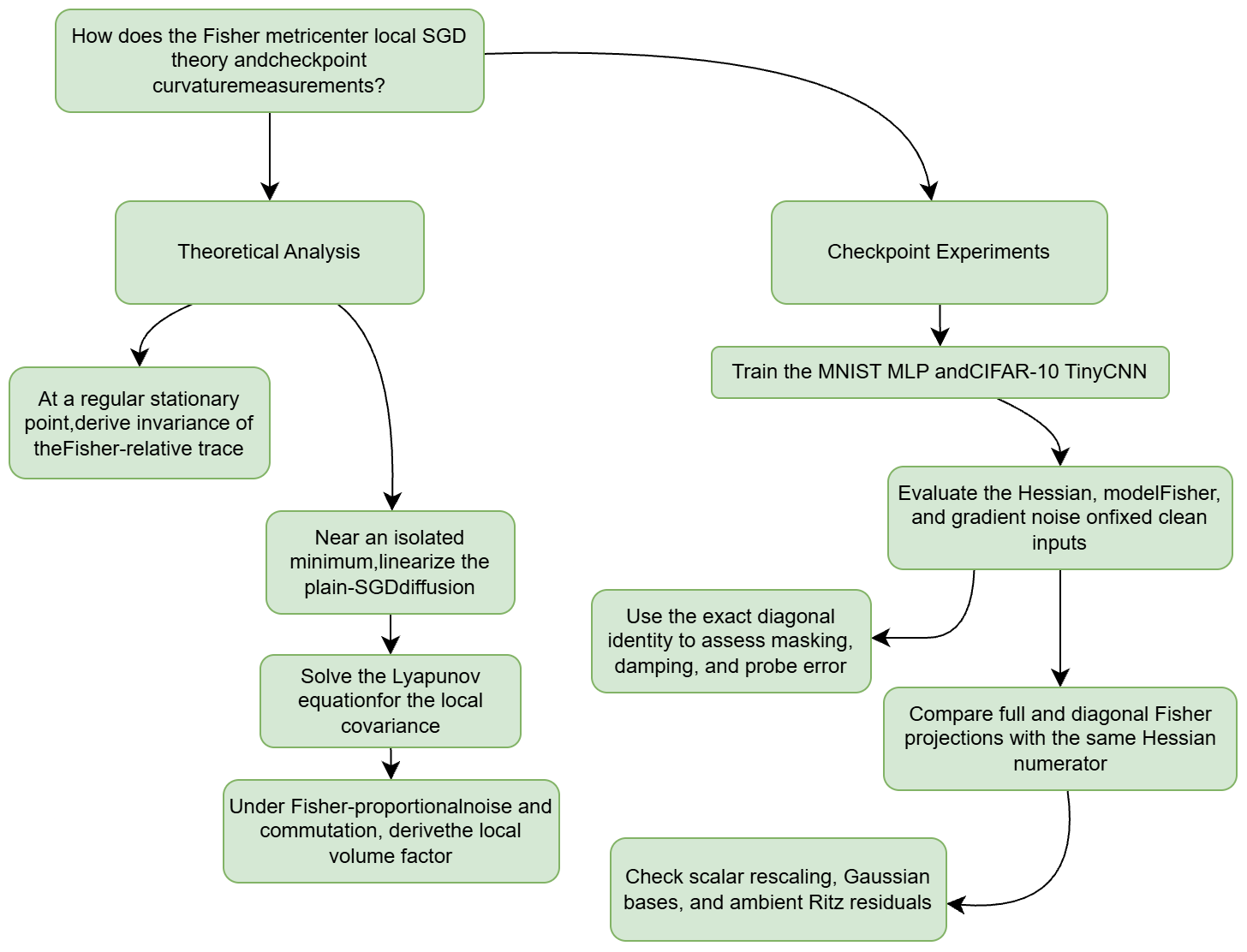}
    \caption{Overview of the research process. The theoretical analysis examines Fisher-relative sharpness at regular stationary points and derives a conditional local volume factor for plain SGD near an isolated minimum. The checkpoint experiments use exact diagonal identities to evaluate the curvature estimates and compare the full and diagonal Fisher in matched subspaces.}
    \label{fig:research_process}
\end{figure}

The main contributions of this paper are as follows:
\begin{enumerate}
\item \textbf{Sharpness in Fisher geometry:} we express sharpness in terms of the Fisher Information Metric, and show that it is invariant under change of coordinates under suitable regularity assumptions.
\item \textbf{Fluctuations and conditional basin volume:} we derive the stationary covariance of the plain-SGD diffusion locally linearized around a critical point. Under the assumption that the gradient noise covariance is proportional to the Fisher, and that the Hessian and Fisher commute, we derive a formula for the volume factor locally based on the determinant of generalized curvature. In order to compare basin masses we also need the heights of the stationary probability density peaks in each basin.
\item \textbf{Checkpoint curvature and noise:} we quantify the effects of damping and of probe uncertainty for momentum-SGD and Adam checkpoints. We then use the layerwise Hessian identity to calibrate masked and damped Hessian diagonal estimates, and compare the batch gradient variances in a clean pool with the diagonal of the model Fisher.
\item \textbf{Effect of Fisher diagonalization:} We compare the full Fisher and its diagonal in a common Fisher--Krylov subspace, using the same checkpoint, projected Hessian and ridge for both. This isolates the effect of removing off-diagonal Fisher entries on the generalized curvature measured along the retained directions. We then repeat the comparison in Gaussian subspaces to examine how the result depends on the choice of directions.

\item \textbf{Scale and directional curvature:} We examine how much of the discrepancy introduced by diagonalization can be explained by a change in scale. For each matched CIFAR-10 checkpoint, we fit a scalar to the projected diagonal Fisher and measure both the remaining matrix error and the change in the generalized eigenvalues. This lets us quantify how much directional information is lost even after correcting for scale.
\end{enumerate}
 
Generalization motivates the study of flatness. We use held-out losses to describe checkpoint performance. Our earlier preprint (arXiv:2606.20469) advanced a broader claim that SGD favors Fisher-flat minima \cite{ahmed2026preprint}. Here we replace that claim with a conditional local volume formula for plain SGD. Relative basin occupancy depends on stationary peak heights that we neither derive nor measure. The checkpoint study instead tests exact diagonal identities and compares the full and diagonal Fisher on matched subspaces.

Figure~\ref{fig:research_process} gives an overview of the theoretical analysis and the checkpoint experiments.

\section{Related Work}

\subsection{Flat Minima and Generalization}

Hochreiter and Schmidhuber made a connection between wide regions of low loss and short descriptions of the network weights \cite{hochreiter1997flat}. Keskar et al.\ empirically found a connection between large batch sizes, sharper solutions and worse test set performance \cite{keskar2017large}. The Entropy-SGD algorithm uses local entropy to prefer wide valleys \cite{chaudhari2017entropy}. Dziugaite and Roy interpret Entropy-SGD as optimizing a data-dependent prior as part of a PAC-Bayes objective \cite{dziugaite2018entropy}. In particular, they analyze the Chaudhari et al.\ implementation and note that the amplitude of the noise used in the inner Langevin is decreased by a factor of $10^3$--$10^4$. This corresponds to an increase by a factor of $10^6$--$10^8$ in the Lipschitz constant of the local-entropy objective, making the argument for smoothness much weaker \cite{dziugaite2018entropy}.

Dinh et al.\ showed that applying function-preserving rescalings to a ReLU network could change the Euclidean trace and spectral norm of the Hessian \cite{dinh2017sharp}. This motivates the analysis of curvature relative to the predictive distribution at a regular stationary point.

\subsection{Reparametrization-Invariant Sharpness Measures}
Jang et al.~\cite{jang2022reparametrization} put forward a sharpness measure that is based on the FIM and is invariant to reparametrizations that also allowed to consider scaling transformations (for ReLU networks), and showed how to use it as a regularizer during training. They stated $g_i=\nabla_\theta\ell_i$ as a row vector, and their Eq.~(6) reads $\mathrm{IGS}=N^{-1}\sum_i g_i F^\dagger g_i^\top$, where $F^\dagger$ is the pseudoinverse of the model Fisher. Our statistic $\mathrm{tr}(G^{-1}H)$ is thus contracting the inverse model Fisher with the Hessian of the loss at the regular stationary point with respect to the observed labels. Kristiadi et al.~\cite{kristiadi2023geometry} carried out a thorough analysis of the geometry of the parameter space of neural networks in the Riemannian framework under the lens of reparametrization, showing that the invariance is an intrinsic property of any neural network as long as the metric is made explicit and the appropriate rules for transformation under reparametrizations are applied. These works in turn provide motivation for explicit treatment of the metric. A related quantity that is used to estimate the asymptotic generalization gap from Takeuchi's information criterion involves the quantity $n^{-1}\mathrm{tr}(H^{-1}C)$ in a regular model at a stationary optimum~\cite{takeuchi1976information,thomas2020interplay}. The applicability of this quantity in the neural tangent kernel regime was studied by Naganuma et al.\ in the preprint arXiv:2602.23219~\cite{naganuma2026takeuchi}. If $C=G$ and both $H$ and $G$ are positive definite then the trace is summing over the inverse of the generalized eigenvalues of the pair $(H,G)$. In our case, the trace is summing over the generalized eigenvalues themselves because our statistic is measuring curvature of the loss in units of the Fisher. The two traces are thus answering two different questions.

\subsection{Sharpness-Aware Minimization}

SAM minimizes the worst-case loss over the Euclidean neighborhood \cite{foret2021sharpness}. Fisher SAM uses the Fisher geometry to define its perturbations \cite{kim2022fisher}. Monge SAM uses a metric induced by the loss surface \cite{jacobsen2025monge}. In our experiments, we use the Fisher metric to measure curvature around a fixed checkpoint.

\subsection{Information Geometry and the Fisher Information Matrix}

The Fisher metric quantifies the local change of the predictive distribution. Under the assumptions of \v{C}encov's theorem it is unique up to a positive scaling factor \cite{cencov1982statistical}. Amari used the Fisher to define natural-gradient updates \cite{amari1998natural}. Martens and Grosse developed K-FAC, which approximates blocks of the Fisher metric by Kronecker products \cite{martens2015optimizing}.

\subsection{SDE Analyses of SGD}

Li, Tai and E developed weak continuous-time approximations to stochastic gradient algorithms and used them to select adaptive hyperparameters \cite{li2017stochastic}. Mandt et al.\ modeled the local fluctuations of stochastic gradient descent near a minimum as an Ornstein--Uhlenbeck process \cite{mandt2017sgd}.

We use the local diffusion approximation to characterize the fluctuations of stochastic gradient descent near an isolated minimum. When the gradient-noise covariance is proportional to the Fisher and the Hessian commutes with the Fisher, the determinant of the generalized curvature enters into the local Gaussian volume factor. Corollary~\ref{cor:flat} gives additional conditions, on the heights of the stationary peaks, noise scales, the approximation errors and the generalized eigenvalues under which the basin-mass ratio grows exponentially with dimension.

\subsection{Implicit Bias of SGD}

Wilson and Izmailov studied Bayesian predictive averaging over weights, including approximations by using deep ensembles and averaging within basins \cite{wilson2020marginal}. Mulayoff and Michaeli studied square linear networks trained with the quadratic loss on whitened inputs where all layers are initialized to the identity (equivalently, in the residual formulation, all residual branches are initialized to zero) \cite{mulayoff2020flat}. In their Lemma~1, they have shown that any minimum reached by gradient flow is flattest in the sense of minimizing the largest Hessian eigenvalue. For a positive-definite target map, they have further shown the convergence of gradient descent under a step-size bound. Their separate characterization of flattest minima describes the balance of gains across the different layers. On the other hand, for single-hidden-layer multivariate ReLU networks with quadratic loss, Nacson et al.\ derived a step-size-dependent bound on the weighted norm of the predictor's Laplacian at linearly stable minima. Furthermore, their Sobolev-space approximation resulted in a separate theorem \cite{nacson2023stability}.

We complement these results by studying the local stationary covariance of plain SGD in fixed Euclidean coordinates. The coordinate-invariance result in Lemma~\ref{lem:reparam} applies to the full Fisher-relative Hessian trace at a regular stationary point. Table~\ref{tab:related_work} summarizes the related work and the research gap addressed here.

\begin{table*}[t]
\centering
\caption{Summary of related work and the research gap addressed in this work.}
\label{tab:related_work}
\renewcommand{\arraystretch}{1.15}
\setlength{\tabcolsep}{4pt}
\begin{tabular}{p{2.8cm} p{2.8cm} p{5.3cm} p{3.9cm}}
\toprule
\textbf{Area} & \textbf{Work} & \textbf{Key Contribution} & \textbf{Relation to this study} \\
\midrule

Flat Minima
& Hochreiter and Schmidhuber~\cite{hochreiter1997flat}
& Linked flat minima with simpler models and better generalization.
& Based on Euclidean flatness. \\

& Keskar et al.~\cite{keskar2017large}
& Connected batch size, sharpness, and generalization.
& No reparametrization invariance. \\

& Chaudhari et al.~\cite{chaudhari2017entropy}
& Proposed Entropy-SGD to favor wide loss valleys.
& Uses non-intrinsic flatness. \\

Reparametrization
& Dinh et al.~\cite{dinh2017sharp}
& Showed Euclidean sharpness is parametrization-dependent.
& Motivates intrinsic sharpness. \\

& Jang et al.~\cite{jang2022reparametrization}
& Proposed a FIM-based reparametrization-invariant sharpness measure, used it as a regularizer, and linked it to generalization via Takeuchi's criterion and a margin argument.
& Studies gradient norms under the Fisher metric. \\

& Kristiadi et al.~\cite{kristiadi2023geometry}
& Analyzed neural-network parameter spaces under reparametrization using Riemannian geometry.
& Provides the transformation rules used in the stationary-point calculation. \\

Sharpness-Aware Optimization
& Foret et al.~\cite{foret2021sharpness}
& Proposed SAM for minimizing local worst-case loss.
& Euclidean perturbation ball; not reparametrization-invariant. \\

Information Geometry
& Amari~\cite{amari1998natural}; \v{C}encov~\cite{cencov1982statistical}
& Established the Fisher metric as the canonical statistical geometry.
& Does not characterize SGD implicit bias. \\

SGD--SDE
& Li et al.~\cite{li2017stochastic}
& Introduced stochastic modified equations as continuous-time SDE approximations of SGD.
& Euclidean treatment; does not incorporate Fisher-Riemannian geometry. \\

Implicit Bias
& Wilson and Izmailov~\cite{wilson2020marginal}; Nacson et al.~\cite{nacson2023stability}
& Studied generalization from a Bayesian/probabilistic perspective, and the effect of SGD step size on implicit bias via minima stability.
& Does not provide an intrinsic parameter-space characterization. \\

\textbf{Our Work}
& \textbf{Proposed framework}
& \textbf{Derives a conditional local basin-volume factor and calibrates checkpoint curvature measurements.}
& \textbf{Separates invariance of the full trace at regular stationary points from the effects of damping and diagonalization at trained checkpoints.} \\

\bottomrule
\end{tabular}
\end{table*}

\section{Theoretical Framework}

In this study we show the coordinate invariance of Fisher-geometric sharpness at regular stationary points and then we derive a conditional approximation to basin mass for the diffusion which is associated with plain mini-batch SGD.

\subsection{Setup: The Statistical Manifold}

Let $f(\cdot\,;\theta): \mathcal{X} \to \mathbb{R}^K$ be a neural network with parameters $\theta \in \mathbb{R}^d$ which define a family of conditional distributions $p(y \mid x; \theta)$. For a fixed input distribution $\nu$ the model Fisher defines a Riemannian metric on any regular parameter region or in an identifiable subspace where $G(\theta)\succ0$. The components of this metric are:
\begin{equation}
    G(\theta)_{ij} \;=\; \mathbb{E}_{x\sim\nu,\,y\sim p(\cdot\mid x;\theta)}\!\left[
        \frac{\partial \log p(y \mid x;\theta)}{\partial \theta_i}
        \frac{\partial \log p(y \mid x;\theta)}{\partial \theta_j}
    \right].
    \label{eq:fim}
\end{equation}
We define \textbf{Fisher-geometric sharpness} at a minimum $\theta^*$ as:
\begin{equation}
    \mathcal{S}_R(\theta^*) \;=\; 
    \mathrm{tr}\!\left(G(\theta^*)^{-1} \nabla^2 \mathcal{L}(\theta^*)\right),
    \label{eq:rsharp}
\end{equation}
where $\nabla^2 \mathcal{L}(\theta^*)$ is the Hessian of the training loss. 

\subsection{Reparametrization Invariance of the FIM Metric}

\begin{lemma}[Reparametrization Invariance]
\label{lem:reparam}

Let $\tilde{\theta}=\phi(\theta)$ be a smooth, invertible reparametrization of the statistical model with nonsingular Jacobian $J$ such that the represented conditional distributions are preserved under the change of coordinates. 
Let $\theta^*$ be a stationary point and let us assume that $G(\theta^*)$ is positive definite. Then the Fisher-geometric sharpness $\mathcal{S}_R$ is invariant under $\phi$. That is,
\begin{equation}
    \mathcal{S}_R(\theta^*)
    =
    \widetilde{\mathcal{S}}_R(\phi(\theta^*)).
\end{equation}
In contrast, the Euclidean sharpness $\mathcal{S}_E=\mathrm{tr}(\nabla^2\mathcal{L})$ is not generally invariant under reparametrization and can become arbitrarily large under suitable transformations.

\end{lemma}

\begin{proof}
Let $\tilde{\theta}=\phi(\theta)$ and let $J=\partial\phi/\partial\theta\in\mathbb{R}^{d\times d}$ denote the nonsingular Jacobian of the reparametrization. Since the conditional probability distribution is preserved under the change of coordinates, the Fisher Information Matrix transforms as a $(0,2)$ tensor:
\begin{equation}
    \tilde{G}(\tilde{\theta}) \;=\; J^{-\top} G(\theta)\, J^{-1}.
    \label{eq:fim_transform}
\end{equation}

From the chain rule we have $\widetilde{\nabla}\widetilde{\mathcal L}(\phi(\theta^*))=J^{-\top}\nabla\mathcal L(\theta^*)$, which corresponds to a stationary point in both coordinate systems. At a stationary point $\theta^*$, where $\nabla\mathcal{L}(\theta^*)=0$, the Hessian transforms can be shown as,
\begin{equation}
    \widetilde{\nabla^2\mathcal{L}}(\tilde{\theta}^*)
    =
    J^{-\top}\nabla^2\mathcal{L}(\theta^*)J^{-1}.
    \label{eq:hess_transform}
\end{equation}

We then substitute \eqref{eq:fim_transform} and \eqref{eq:hess_transform} into \eqref{eq:rsharp}:
\begin{align}
    \mathcal{S}_R(\tilde{\theta}^*) 
    &= \mathrm{tr}\!\left(\tilde{G}^{-1}\,
        \widetilde{\nabla^2\mathcal{L}}\right) \notag \\
    &= \mathrm{tr}\!\left(
        (J^{-\top} G J^{-1})^{-1}\,
        J^{-\top}\nabla^2\mathcal{L}\,J^{-1}
    \right) \notag \\
    &= \mathrm{tr}\!\left(
        J G^{-1} J^{\top}\,
        J^{-\top}\nabla^2\mathcal{L}\,J^{-1}
    \right) \notag \\
    &= \mathrm{tr}\!\left(
        J G^{-1} \nabla^2\mathcal{L}\, J^{-1}
    \right) \notag \\
    &= \mathrm{tr}\!\left(
        G^{-1}\nabla^2\mathcal{L}
    \right) 
    \;=\; \mathcal{S}_R(\theta^*),
\end{align}
where the last step is uses cyclicity. This is the standard invariance of the trace of an endomorphism under a change of coordinates.

For Euclidean sharpness let us consider the rescaling symmetry of a two-layer network with positively homogeneous activations, $W_1\mapsto\alpha W_1$ and $W_2\mapsto\alpha^{-1}W_2$, where $\alpha>0$. This transformation preserves the network function. With $J=\mathrm{diag}(\alpha I,\alpha^{-1}I)$, the Euclidean Hessian trace transforms as
\begin{equation}
\widetilde{\mathcal S}_E
=
\alpha^{-2}\mathrm{tr}(H_{11})
+
\alpha^2\mathrm{tr}(H_{22}),
\end{equation}
where $H_{11}$ and $H_{22}$ denote the corresponding diagonal Hessian blocks. Furthermore, we know that Euclidean sharpness is parameterization-dependent and that it can become arbitrarily large under suitable rescaling even though the represented network function remains unchanged \cite{dinh2017sharp}.

\end{proof}

\begin{remark}
Under the regularity and statistical invariance conditions of \v{C}encov's theorem \cite{cencov1982statistical}, the Fisher Information Metric is uniquely characterized, up to a positive multiplicative constant, by its invariance under sufficient statistics. This theorem establishes the FIM as a canonical Riemannian metric for statistical models \cite{jang2022reparametrization, kristiadi2023geometry}.
\end{remark}

\begin{remark}[Scope of geometric invariance]
The invariance result assumes a nonsingular Fisher metric on the parameter space or identifiable subspace under consideration. For every finite input pool that was evaluated here, the ambient Fisher was singular, as its rank is bounded by $N(K-1)<d$ (Section~\ref{sec:operators}). It is important to note that continuous function-preserving symmetries can impose additional null directions. Furthermore, invariance of the geometric sharpness statistic does not imply invariance of ordinary Euclidean SGD dynamics under arbitrary reparametrizations.
\end{remark}

\subsection{Local SGD Fluctuations and Fisher-Geometric Basin Volume}

\begin{assumption}[Mini-batch Gradient Noise]
\label{ass:noise}

Let the stochastic gradient be expressed as
\begin{equation}
\nabla\widetilde{\mathcal{L}}(\theta)
=
\nabla\mathcal{L}(\theta)+\xi_B(\theta),
\end{equation}
where the noise satisfies
\begin{equation}
\mathbb{E}[\xi_B(\theta)]=0,
\qquad
\mathrm{Cov}[\xi_B(\theta)]
=
\frac{1}{B}C(\theta).
\end{equation}

Here, $C(\theta)$ denotes the covariance of individual example gradients under independent sampling. Positive definiteness in Theorem~\ref{thm:main} is an assumption on the law driving the modeled dynamics, restricted to their stated space. A centered covariance from $M$ gradient observations has rank at most $M-1$. The finite-pool diagnostics cannot verify ambient positive definiteness.

\end{assumption}

\begin{remark}[Scope of the noise approximation]
Under independent mini-batch sampling, the gradient-noise covariance scales as $C(\theta)/B$, and the corresponding first-order SGD SDE has a diffusion covariance coefficient of $\eta C(\theta)/B$. In applications, we approximate $C(\theta)\approx c(\theta)G(\theta)$, but this remains a modelling assumption where $c(\theta)>0$ is not necessarily equal to one. The diagonal empirical diagnostics in Section~\ref{sec:covariance} examine how closely the gradient covariance aligns with the Fisher information. However, these measurements only consider the diagonal entries and therefore cannot establish proportionality between the full matrices.
\end{remark}

\begin{theorem}[Local Stationarity and Conditional Fisher-Geometric Basin Mass]
\label{thm:main}
Let us consider the continuous-time approximation of mini-batch SGD in \eqref{eq:sde} under the stated Assumption~\ref{ass:noise}. Let us consider $\theta_i^*$ to be an isolated stationary local minimum with $H_i^*=\nabla^2\mathcal L(\theta_i^*)\succ0$ and $C_i^*=C(\theta_i^*)\succ0$ in fixed Euclidean coordinates on a $d$-dimensional parameter space. If we consider a fixed linear subspace then the same result applies to the dynamics that was obtained by orthogonally projecting the drift and noise onto that subspace. Furthermore, it also applies to the ambient linearized dynamics which starts in the subspace, provided that the drift preserves it and the noise increments remain within it. In either case, the matrices and determinants below are taken on the space where these dynamics are defined. Under the local linearization of the loss gradient and the constant-diffusion approximation, the dynamics near $\theta_i^*$ form an Ornstein--Uhlenbeck process with a unique stationary law
\begin{equation}
\rho_{\mathrm{loc},i}^* = \mathcal N(\theta_i^*,\Sigma_i),
\qquad
H_i^*\Sigma_i+\Sigma_iH_i^*=\frac{\eta}{B}C_i^*,
\label{eq:theorem1_lyapunov}
\end{equation}
where
\begin{equation}
\Sigma_i=\frac{\eta}{B}\int_0^\infty
  e^{-H_i^*s}C_i^*e^{-H_i^*s}\,ds.
\label{eq:theorem1_cov}
\end{equation}
Let us assume that the full diffusion has a stationary density $\rho^*$ and that its leading local shape in each well-separated basin $\mathcal B_i$ can be described by the Gaussian fluctuations. We can further assume that in the small-noise limit, the Gaussian neighborhood accounts for the leading-order mass of the basin and that the basin boundary remains far from the minimum compared with the local fluctuation scale. If we then denote the unknown stationary peak height by $a_i=\rho^*(\theta_i^*)$, then the Laplace approximation gives
\begin{equation}
\pi^*(\mathcal B_i)\approx
  a_i(2\pi)^{d/2}\det(\Sigma_i)^{1/2}.
\label{eq:theorem1_general_mass}
\end{equation}
If furthermore $C_i^*=c_i^*G_i^*$ for $c_i^*>0$ and $H_i^*G_i^*=G_i^*H_i^*$, then
\begin{equation}
\boxed{\;
\pi^*(\mathcal B_i)\approx
 a_i\left(\frac{\pi\eta c_i^*}{B}\right)^{d/2}
 \det\!\left((G_i^*)^{-1}H_i^*\right)^{-1/2}.
\;}
\label{eq:theorem1_fisher_mass}
\end{equation}
Thus, the \emph{local volume factor} depends on the determinant of the Hessian relative to the Fisher metric. However, this result does not determine the stationary peak heights $a_i$ or establish a global Gibbs stationary density. Furthermore, ordering the minima using this determinant is not necessarily the same as ordering them using the Fisher-geometric sharpness $\mathcal S_R(\theta_i^*)=\mathrm{tr}((G_i^*)^{-1}H_i^*)$.
\end{theorem}

\begin{proof}

\textbf{Step 1: SDE Derivation.}
Mini-batch SGD iterates as
$\theta_{t+1} = \theta_t - \eta\nabla\tilde{\mathcal{L}}(\theta_t)$,
where, $\nabla\tilde{\mathcal{L}} =\nabla\mathcal{L}+\xi_t$ and $\xi_t$ denotes the stochastic gradient noise.

By Assumption~\ref{ass:noise},
$\mathbb{E}[\xi_t]=0$ and $\mathrm{Cov}[\xi_t] =B^{-1}C(\theta_t)$.

Under a Gaussian noise approximation,
\begin{equation}
\xi_t \approx
\frac{1}{\sqrt{B}}
C(\theta_t)^{1/2}\zeta_t,
\qquad
\zeta_t\sim\mathcal{N}(0,I).
\end{equation}

Using the first-order continuous-time weak approximation with time step $\Delta t=\eta$ \cite{li2017stochastic}, we obtain the It\^{o} SDE
\begin{equation}
d\theta_t
=
-\nabla\mathcal{L}(\theta_t)\,dt
+
\sqrt{\frac{\eta}{B}}
C(\theta_t)^{1/2}\,dW_t.
\label{eq:sde}
\end{equation}

\textbf{Step 2: Fokker--Planck Equation.}
Let $\rho(\theta,t)$ be the probability density of the continuous-time SGD process. Under the It\^{o} interpretation of the SDE, the corresponding Fokker--Planck equation is
\begin{equation}
\frac{\partial \rho}{\partial t}
=
\nabla\cdot\left(\rho\nabla\mathcal{L}\right)
+
\frac{\eta}{2B}
\sum_{i,j=1}^{d}
\frac{\partial^2}{\partial\theta_i\partial\theta_j}
\left(C_{ij}(\theta)\rho\right),
\label{eq:fp_general}
\end{equation}
where $C(\theta)$ is the covariance matrix of individual-example gradients.

In a neighbourhood $\mathcal{U}$ of a local minimum $\theta^*$, we adopt the local constant-diffusion approximation
\begin{equation}
C(\theta)\approx C^*
:=C(\theta^*).
\end{equation}

Under this approximation the derivatives of the diffusion matrix are neglected and the local Fokker--Planck equation becomes
\begin{equation}
\frac{\partial\rho}{\partial t}
\approx
\nabla\cdot\left(\rho\nabla\mathcal{L}\right)
+
\frac{\eta}{2B}
\nabla\cdot\left(C^*\nabla\rho\right),
\label{eq:fp}
\end{equation}
and in the special case $C^*=c^*G^*$,
\begin{equation}
\frac{\partial\rho}{\partial t}
\approx
\nabla\cdot\left(\rho\nabla\mathcal{L}\right)
+
\frac{\eta c^*}{2B}
\nabla\cdot\left(G^*\nabla\rho\right).
\end{equation}

Because the diffusion coefficient is constant within this local approximation, the It\^{o} and Stratonovich interpretations coincide. One thing to note is that this approximation is intended to describe local stochastic fluctuations near $\theta^*$ rather than the global dynamics across distinct loss basins.

\textbf{Step 3: Local Stationary Distribution.}

We characterize the stationary fluctuations of the continuous-time SGD approximation near a local minimum $\theta^*$.

Let
\begin{equation}
H^* = \nabla^2\mathcal{L}(\theta^*),
\qquad
C^* = C(\theta^*).
\end{equation}

For the current local analysis, we assume that $H^*$ is positive definite in the parameter subspace under consideration and that $C^*$ is positive definite.

Since $\nabla\mathcal{L}(\theta^*)=0$, the loss gradient admits the local linear approximation
\begin{equation}
\nabla\mathcal{L}(\theta)
\approx H^*(\theta-\theta^*).
\end{equation}

Defining $X_t=\theta_t-\theta^*$ and using the constant-diffusion approximation from Step 2, the SGD SDE becomes
\begin{equation}
dX_t =
-H^*X_t\,dt
+
\sqrt{\frac{\eta}{B}}\,
(C^*)^{1/2}dW_t.
\label{eq:local_ou}
\end{equation}

The linearized process is a multivariate Ornstein--Uhlenbeck process, as in the local SGD analysis of Mandt et al.~\cite{mandt2017sgd}. Positive definiteness of $H^*$ gives a unique stationary Gaussian distribution
\begin{equation}
X_\infty \sim \mathcal{N}(0,\Sigma^*),
\end{equation}
where, $\Sigma^*$ is the stationary covariance.

Applying It\^{o}'s formula to $X_tX_t^\top$ and taking expectations at stationarity gives the continuous-time Lyapunov equation
\begin{equation}
H^*\Sigma^*+\Sigma^*H^*
=
\frac{\eta}{B}C^*.
\label{eq:lyapunov}
\end{equation}

The unique solution is
\begin{equation}
\Sigma^*
=
\frac{\eta}{B}
\int_0^\infty
e^{-H^*s}C^*e^{-H^*s}\,ds.
\label{eq:stationary_cov}
\end{equation}

Consequently, the stationary density of the locally linearized process is
\begin{equation}
\rho_{\mathrm{loc}}^*(\theta)
=
\frac{
\exp\left[
-\frac12(\theta-\theta^*)^\top
(\Sigma^*)^{-1}
(\theta-\theta^*)
\right]
}{
(2\pi)^{d/2}\det(\Sigma^*)^{1/2}
}.
\label{eq:local_stationary}
\end{equation}

Under the additional Fisher-structured noise condition $C^*=c^*G^*$, the local OU covariance satisfies
\begin{equation}
H^*\Sigma^*+\Sigma^*H^*
=
\frac{\eta c^*}{B}G^*.
\end{equation}

If $H^*$ and $G^*$ commute, this simplifies to
\begin{equation}
\Sigma^*
=
\frac{\eta c^*}{2B}
(H^*)^{-1}G^*.
\label{eq:commuting_cov}
\end{equation}

The Lyapunov equation must be retained in the general case where $H^*$ and $C^*$ do not commute because the local stationary fluctuations depend jointly on the loss Hessian and the gradient-noise covariance. When the noise covariance is related to the Fisher matrix the Lyapunov equation provides a local relationship between the SGD dynamics and Fisher geometry without requiring a global Gibbs stationary density or detailed balance. Thomas et al.\, observed a strong alignment of gradient second moments, Hessians and Fishers with differing scales in their experiments \cite{thomas2020interplay}. At a stationary point, the mean gradient vanishes and its second moment becomes equal to its covariance. Based on these relationships, we can also consider an alternative local model where $C^*=cH^*$. In this case, the unique Lyapunov solution is  $\Sigma^*=(\eta c/2B)I$, and the Gaussian volume factor depends only on $c$, $\eta/B$ and dimension. However, the global peak heights can still differ across different basins.

Zhang et al.\ \cite{zhang2026superlinear} derived a noise model that is proportional to $\mathbb E_p[h_p^2]$ at leading order, where $h_p$ is the per-example Hessian and the square is a matrix product. They have reported the approximate commutation of $C$ and $H$ and layerwise empirical relations $C_{ii}\propto H_{ii}^{\gamma}$ with the fitted exponents $1\leq\gamma\leq2$ in the fully connected layers they studied using the Hessian eigenbasis. In their study, a diagonal power law leaves the off-diagonal covariances unspecified but in our study the Fisher-relative determinant formula requires the full local relation $C^*=cG^*$ and exact commutation of $H^*$ with $G^*$.

\textbf{Step 4: Probability Mass via Laplace Approximation.}

We now relate the local stationary fluctuations derived in Step 3 to the probability mass associated with a loss basin.

Let $\mathcal{B}_i$ denote a basin containing a stable local minimum $\theta_i^*$ and then define
\begin{equation}
H_i^*=\nabla^2\mathcal{L}(\theta_i^*),
\qquad
G_i^*=G(\theta_i^*),
\qquad
\ell_i^*=\mathcal{L}(\theta_i^*)\geq 0.
\end{equation}

Since $\nabla\mathcal{L}(\theta_i^*)=0$, the second-order Taylor expansion gives
\begin{equation}
\mathcal{L}(\theta)
\approx
\ell_i^*
+
\frac{1}{2}
(\theta-\theta_i^*)^\top
H_i^*(\theta-\theta_i^*).
\end{equation}

Let us suppose that the full SGD diffusion admits a stationary density $\rho^*(\theta)$ and that its leading local behavior within each sufficiently well-separated basin can be approximated by the Gaussian stationary solution derived in Step 3. If we then denote the stationary density at the minimum by $a_i=\rho^*(\theta_i^*)$ the local approximation becomes
\begin{equation}
\rho^*(\theta)
\approx
a_i\exp\left[
-\frac{1}{2}
(\theta-\theta_i^*)^\top
\Sigma_i^{-1}
(\theta-\theta_i^*)
\right],
\end{equation}
where $\Sigma_i$ satisfies the Lyapunov equation
\begin{equation}
H_i^*\Sigma_i+\Sigma_i H_i^*
=
\frac{\eta}{B}C_i^*.
\end{equation}

The stationary probability mass of the basin is
\begin{equation}
\pi^*(\mathcal{B}_i)
=
\int_{\mathcal{B}_i}\rho^*(\theta)\,d\theta.
\end{equation}

If the noise level is low and if we assume that the main contribution comes from the local Gaussian neighborhood and that the basin boundary is sufficiently distant relative to the fluctuation scale then the Laplace approximation gives the following, 
\begin{align}
\pi^*(\mathcal{B}_i)
&\approx
a_i\int_{\mathbb{R}^d}
\exp\left[
-\frac{1}{2}
(\theta-\theta_i^*)^\top
\Sigma_i^{-1}
(\theta-\theta_i^*)
\right]d\theta
\notag\\
&=
a_i(2\pi)^{d/2}
(\det\Sigma_i)^{1/2}.
\label{eq:basin_mass_general}
\end{align}

Under the additional Fisher-structured noise condition $C_i^*=c_i^*G_i^*$, and when $H_i^*$ and $G_i^*$ commute, Step 3 gives
\begin{equation}
\Sigma_i
=
\frac{\eta c_i^*}{2B}
(H_i^*)^{-1}G_i^*.
\end{equation}

Taking the determinants yields
\begin{equation}
\det\Sigma_i
=
\left(\frac{\eta c_i^*}{2B}\right)^d
\frac{\det G_i^*}{\det H_i^*}.
\end{equation}

Substituting into \eqref{eq:basin_mass_general}, we obtain
\begin{equation}
\boxed{
\pi^*(\mathcal{B}_i)
\approx
a_i
\left(\frac{\pi\eta c_i^*}{B}\right)^{d/2}
\left(
\frac{\det G_i^*}{\det H_i^*}
\right)^{1/2}.
}
\label{eq:basin_mass_laplace}
\end{equation}

Since,
\begin{equation}
\frac{\det H_i^*}{\det G_i^*}
=
\det\left((G_i^*)^{-1}H_i^*\right)
=
\prod_{j=1}^{d}\lambda_{i,j},
\end{equation}
where $\lambda_{i,j}>0$ are the generalized eigenvalues of the Hessian relative to the Fisher metric, the basin mass can be expressed as
\begin{equation}
\pi^*(\mathcal{B}_i)
\approx
a_i
\left(\frac{\pi\eta c_i^*}{B}\right)^{d/2}
\prod_{j=1}^{d}\lambda_{i,j}^{-1/2}.
\label{eq:basin_mass_fisher}
\end{equation}

Consequently, for two minima $\theta_A^*$ and $\theta_B^*$, the relative basin mass satisfies
\begin{equation}
\frac{\pi^*(\mathcal{B}_A)}
     {\pi^*(\mathcal{B}_B)}
\approx
\frac{a_A}{a_B}
\left(\frac{c_A^*}{c_B^*}\right)^{d/2}
\left(
\frac{\det G_A^*/\det H_A^*}
     {\det G_B^*/\det H_B^*}
\right)^{1/2}.
\label{eq:basin_mass_ratio}
\end{equation}

If the stationary peak densities and local noise scales are the same across different minima, then the minima with smaller $\det((G_i^*)^{-1}H_i^*)$ will have larger basin probability masses under this approximation. However, the local analysis cannot determine the peak densities $a_i$ because they also depend on the global stochastic dynamics and transitions between basins. Furthermore, a smaller determinant does not necessarily mean a smaller Fisher-geometric sharpness $\mathcal{S}_R=\mathrm{tr}(G^{-1}H)$ unless we are making additional assumptions about the eigenvalues.
\end{proof}

\begin{corollary}[Conditional Basin Preference under Asymptotic Isotropy]
\label{cor:flat}
Let $\theta_A^*$ and $\theta_B^*$ be two minima that satisfy all the conditions for the Fisher-geometric basin-mass approximation that is stated in Theorem~\ref{thm:main}. Then their basin probability masses satisfy
\begin{equation}
\frac{\pi^*(\mathcal B_A)}{\pi^*(\mathcal B_B)}
\approx
\frac{a_A}{a_B}
\left(\frac{c_A^*}{c_B^*}\right)^{d/2}
\left[
\frac{\det((G_B^*)^{-1}H_B^*)}
     {\det((G_A^*)^{-1}H_A^*)}
\right]^{1/2}.
\label{eq:cor1_conditional_ratio}
\end{equation}
Now let us consider a sequence of problems where the dimension tends to infinity, $d\to\infty$. We then further assume that the local noise scales are equal such that $c_A^*=c_B^*$, and that the peak densities are satisfying the condition $\log(a_A/a_B)=o(d)$. We also assume that the combined logarithmic error from the local Gaussian and the Laplace approximation is $o(d)$. And finally we assume that the generalized Hessian eigenvalues $\lambda_{i,j}>0$ become nearly equal relative to their mean as the dimension increases, such that
\begin{equation}
\max_{1\le j\le d}
\left|
\frac{\lambda_{i,j}}{\mathcal S_R(\theta_i^*)/d}-1
\right|\longrightarrow0,
\qquad i\in\{A,B\}.
\label{eq:cor1_isotropy}
\end{equation}
Then,
\begin{equation}
\log\frac{\pi^*(\mathcal B_A)}{\pi^*(\mathcal B_B)}
=
\frac d2\log\frac{\mathcal S_R(\theta_B^*)}
                    {\mathcal S_R(\theta_A^*)}
+o(d).
\label{eq:cor1_isotropic_mass}
\end{equation}
If $\liminf_{d\to\infty}\mathcal S_R(\theta_B^*)/\mathcal S_R(\theta_A^*)>1$, then the preceding hypotheses imply that $\log[\pi^*(\mathcal B_A)/\pi^*(\mathcal B_B)]$ is bounded below by a positive multiple of $d$ for a sufficiently large $d$. This conclusion concerns a sequence of problems with increasing dimension. The fixed-dimensional checkpoint experiments do not test that limit.
\end{corollary}

\begin{proof}
Taking the ratio of \eqref{eq:theorem1_fisher_mass} at the two minima yields \eqref{eq:cor1_conditional_ratio}. Let $m_i=\mathcal S_R(\theta_i^*)/d$ and under the isotropy condition, $\lambda_{i,j}=m_i(1+o(1))$ uniformly in $j$, so
\begin{equation}
\log\det((G_i^*)^{-1}H_i^*)
=\sum_{j=1}^d\log\lambda_{i,j}
=d\log m_i+o(d).
\end{equation}
Taking logarithms of \eqref{eq:cor1_conditional_ratio}, and using the assumptions on $a_i$, $c_i^*$, and approximation errors, gives \eqref{eq:cor1_isotropic_mass}.
\end{proof}

\begin{figure}[htbp]
    \centering
    \includegraphics[width=\linewidth]{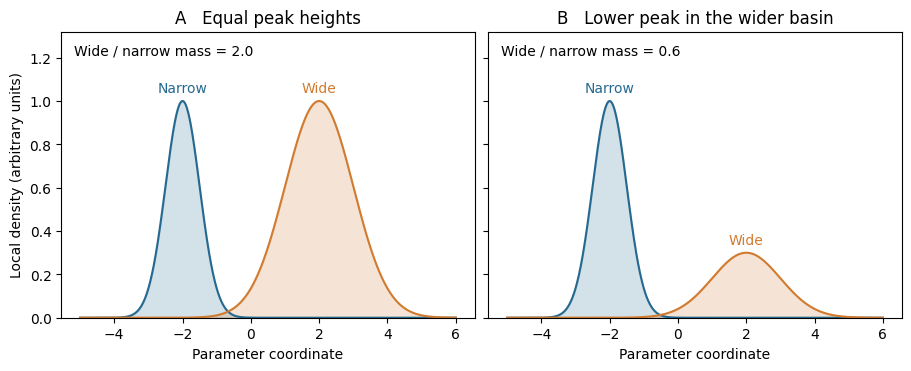}
    \caption{Schematic local Gaussian profiles. With equal peak heights, the wider profile has twice the mass of the narrower one. Keeping both widths fixed and reducing the wider profile's peak height to 30\% of its original value changes the wide-to-narrow mass ratio from 2 to 0.6.}
    \label{fig:basin_mass1}
\end{figure}

\begin{remark}
Under the Fisher-proportional noise and commutation assumptions which is stated in Theorem~\ref{thm:main}, the local Gaussian volume factor at fixed $d$, $c_i^*$ and $\eta/B$ is proportional to $\det((G_i^*)^{-1}H_i^*)^{-1/2}$. Thus, an unconditional trace-based flat-minimum preference does not follow from Theorem~\ref{thm:main}.
\end{remark}
Figure~\ref{fig:basin_mass1} illustrates how the stationary peak height affects the mass associated with a given local Gaussian width.

\section{Methodology}\label{sec:methods}

\subsection{Training and checkpoint selection}
For our main experiments, we ran 30 experiments (15 for each dataset) for which we have 150 rows of measurements. We trained a multilayer perceptron model (MLP) on the MNIST dataset with $d = 269{,}322$ parameters for 20 epochs. Also, we trained a TinyCNN on the CIFAR-10 dataset with $d = 1{,}070{,}794$ parameters for 30 epochs. For the momentum parameter, we had set it to $\beta = 0.9$ in all the SGD runs. We know that for an approximately constant gradient the usual momentum buffer approaches the gradient divided by $1-\beta$ that gives a drift step $\eta/(1-\beta)=10\eta$ after the initial transient. It is important to note that the buffer correlates successive updates so if we substitute this drift scale into the plain-SGD diffusion then, we would need to perform a separate noise calculation. The diffusion in \eqref{eq:sde} corresponds to plain mini-batch SGD. We used a fixed number of epochs for each dataset so that $B=32$ corresponds to roughly 16 times more updates than $B=512$. We used random crops and horizontal flips during the CIFAR-10 training. We also used fixed training inputs without any data augmentation when measuring curvature and covariance. All the results that are reported are for the last epoch (unless stated otherwise) as the mean $\pm$ sample standard deviation over three independent training runs (different training seeds). As for the studies while evaluating the learning rates we used a single seed and is explicitly labelled as $n=1$ and have no between seed standard deviation. Since the model architecture and parameter counts differ, we cannot make a quantitative comparison of sharpness values between the two datasets.

For MNIST we used an MLP with two fully connected hidden layers and each contained 256 neurons and used ReLU activation and for CIFAR-10 we used a TinyCNN that consisted of two padded $3\times3$ convolutional layers with 32 and 64 output channels respectively. Each convolutional layer is followed by a ReLU activation function and a $2\times2$ max-pooling operation. The resulting features are then passed through a fully connected layer with 256 neurons and ReLU activations before reaching the final ten class output layer. We have kept the learning rates fixed during each training run and then used zero weight decay for both the optimizers. As for the repeated experiments we have used three different training seeds (namely, 0, 1, and 2), whereas the learning rate ablations were done on a single seed run (seed 0).

For the three batch sizes, we used a fixed learning rate of $0.01$. For the learning rate sweep, we used $B=128$ and reused the corresponding reference runs. We measured curvature every five epochs, giving us four measurement points per MNIST run and six per CIFAR-10 run. The training batches were shuffled for each epoch. For CIFAR-10, we used random cropping with four pixels of padding. To calculate the clean training and test losses, we used the full training and test splits, respectively, with deterministic normalization and batch size of $512$. For measuring the excess kurtosis of batch gradients, we drew an extra $200$ batches and selected $50$ parameter coordinates (with seed $4321$) and then averaged the coordinatewise excess kurtosis over the coordinates whose standard deviation was greater than $10^{-10}$.

\subsection{Curvature and gradient-noise estimation}
For the main checkpoint diagnostics, we used a fixed permutation with seed $1234$ to select $N=4096$ MNIST training images and $N=2048$ CIFAR-10 training images, without any data augmentation. To estimate the Hessian diagonal, we used ten Rademacher probes per group, with ten independent groups for MNIST and three for CIFAR-10. We calculated the within-checkpoint standard error by dividing the sample standard deviation of the group estimates by the square root of the number of groups. For covariance estimation at each checkpoint, we used $K=200$ diagnostic batches for MNIST and $K=100$ for CIFAR-10. These batches were sampled independently across batches, without replacement within each batch, and had the same batch size as that used during training.

We computed the model Fisher diagonal $f_j$ by summing over all ten classes and then weighted them by their predicted probabilities. After which we then averaged over the evaluation inputs. For the observed-label cross-entropy Hessian $H$, we used independent Rademacher probes $z$ to estimate its diagonal that was based on the identity $\operatorname{diag}(H)=\mathbb{E}[z\odot Hz]$. We denote the estimated Hessian diagonal by $\hat h_j$ and the estimated variance of the batch-mean gradient for coordinate $j$ by $s_j$. Using these quantities, we report:
\begin{equation}
 S_E=\sum_j \hat h_j,\quad S_{\mathrm{diag}}(\lambda)=\sum_{j=1}^d\frac{\hat h_j}{f_j+\lambda},
 \quad S_{\Sigma}(\lambda)=\sum_j\frac{\hat h_j}{s_j+\lambda}.
\end{equation}
These estimates preserve the signs of the Hessian contributions. For the masked diagonal Fisher estimator $S_{\mathrm{diag},\mathrm{mask}}$, we sum the ratios $\hat h_j/f_j$ only over those coordinates where $f_j>10^{-6}$. Throughout the results, we use $S_{\mathrm{diag}}(\lambda)$ to represent the damped diagonal Fisher estimator. However, the intrinsic trace $\mathcal S_R$ defined in \eqref{eq:rsharp} uses the inverse of the full Fisher on a regular space.

\subsection{Exact diagonal reference for the evaluated architectures}
Let $u(x;\theta)$ represent the logits, $p=\operatorname{softmax}(u)$ the predicted class probabilities, $e_y$ the observed class vector, and $J_j=\partial_j u$. When the ReLU activations and pooling decisions remain fixed then each logit is affine in the weights and biases of any single layer provided that the parameters of the other layers are held fixed. This also applies to convolutional weights even if they are shared across different spatial positions. Therefore, for any two parameters belonging to the same layer, we have $\partial^2_{jk}u=0$ within that region. Botev, Ritter and Barber showed that the within-layer blocks of the Hessian and the generalized Gauss--Newton matrix are equal for piecewise-linear feedforward networks \cite{pmlr-v70-botev17a}. In the case of softmax cross-entropy these blocks are also equal to the corresponding within-layer model Fisher blocks. By differentiating the observed-label loss for a single input, we obtain
\begin{equation}
 \partial^2_{jj}\ell=J_j^\top(\operatorname{Diag}(p)-pp^\top)J_j+
 (p-e_y)^\top\partial^2_{jj}u.
\end{equation}
The first term corresponds to the model Fisher entry for that input, obtained by summing over all classes. Since the second derivatives of the logits vanish for parameters within the same layer on a fixed activation and pooling branch, averaging over the same clean inputs with the same loss reduction gives $H_{jj}=f_j$, wherever the derivatives exist. This equality does not require the model to be at a stationary point and it does not depend on any assumption about the observed labels. 

For $\lambda>0$, the exact diagonal target and the undamped masked target are given by
\begin{equation}
 T(\lambda)=\sum_j\frac{f_j}{f_j+\lambda},\qquad
 T_{\rm mask}=\#\{j:f_j>10^{-6}\}.
 \label{eq:diag_ref}
\end{equation}
In the undamped limit we have the precise value $T(0^+)=\#\{j:f_j>0\}$ (we are neglecting coordinates for which the Fisher has a zero entry). For the exact undamped masked target the sum is restricted to the selected mask and hence equals the number of coordinates retained in the mask. In this way we have $0\le T(\lambda)\le d$, and we can observe that the sum decreases as the damping parameter increases. For each run we have recovered the masked reference by multiplying the recorded fraction of active coordinates by $d$ and then rounding it to the nearest integer. This reference was compared with the signed Hutchinson sum which was also available from the same run. We have saved the threshold counts and the trace estimates as scalar records but it is important to note that in order to compute the exact value of the damped sum, we would need the individual diagonal entries of the Fisher $f_j$.

\subsection{Matrix-free operator comparisons}\label{sec:operators}
For the primary comparisons, we used the final momentum-SGD checkpoints with a batch size of $B=128$ and a learning rate of $\eta=0.01$, across three training seeds (0, 1, and 2). For the supplementary MNIST TinyCNN experiment, we used a single input channel and resized the MNIST images to $32\times32$ with the model trained for 20 epochs using the same optimizer settings. For all operator comparisons, we used 2048 clean training images selected using seed 1234 for both datasets including the MLP validation at $k=48$. We computed the Hessian actions by differentiating the directional gradient. For the model Fisher, given the input logit Jacobian $J$ we computed the action using $J^\top(\operatorname{Diag}(p)-pp^\top)Jv$ and averaged it over the selected inputs. We used the exact class-summed Fisher diagonal as the competing denominator.

With $K=10$ classes, each input generates a matrix of rank at most $K-1$. In our case, since we used a pool of 2048 images for both datasets we have $\operatorname{rank}(G)\le18432$ for the projected comparisons. For the masked diagonal and covariance diagnostics where we used a pool of 4096 images on MNIST this bound is increased to $36,864$. In both cases this bound is less than the dimensionality of the parameters. On these pools the ambient inverse in \eqref{eq:rsharp} is not defined. In these cases, we have measured the generalized curvature on the Fisher--Krylov subspace that we retain by using the following projected pencils.

Let $D=\operatorname{Diag}(\operatorname{diag}G)$ and let $Q_k$ contain the Fisher--Krylov basis vectors used for both comparisons. In order to construct this basis we have started with $Gz$ where $z$ is a standard Gaussian vector generated using seed 12. We have then repeatedly applied $G$ and reorthogonalized each new vector against the previously obtained basis vectors. Using this common basis, we have then projected the observed-label cross-entropy Hessian, the model Fisher, and its diagonal to obtain $H_k=Q_k^\top H Q_k$, $G_k=Q_k^\top G Q_k$, and $D_k=Q_k^\top D Q_k$ respectively.

For the primary comparison, we have defined $g_{\max}=\lambda_{\max}(G_k)$ and then retained the eigenvectors of $G_k$ whose eigenvalues were greater than $\max(10^{-15},10^{-4}g_{\max})$. We have denoted the matrix containing these retained eigenvectors by $V$. Both the generalized eigenvalue problems used $V^\top H_kV$ as the numerator while their denominators used $V^\top G_kV+\rho I$ and $V^\top D_kV+\rho I$, respectively. We used the same ridge parameter $\rho=10^{-8}g_{\max}$ for both comparisons.

It is important to note that these comparisons are restricted to the directions selected by repeated applications of $G$ and the retention cutoff determined from the spectrum of $G_k$. Therefore, the agreement between the projected Hessian and the Fisher is assessed only on these retained directions rather than over the entire parameter space. For a retained rank $r$, we have measured the mean absolute deviation (MAD) of the generalized eigenvalues from one, defined as $\mathrm{MAD}=r^{-1}\sum_{j=1}^{r}|\mu_j-1|$.

For investigating the primary global Frobenius discrepancy, we have used 12 Rademacher probes with seed 2026 and then calculated the square root of the ratio between the accumulated squared action norms. For the extended MLP and single-checkpoint TinyCNN validations, we increased the number of probes to 24. In the extended TinyCNN controls, we have generated orthonormal random bases using QR factorization of Gaussian matrices at $k=12$ and $k=24$, with seeds 41 and 59.

For the three matched CIFAR-10 TinyCNN and three MNIST MLP checkpoints corresponding to training seeds 0, 1, and 2. We used the same Gaussian basis seeds, retention cutoff and ridge rules. We reported both Gaussian controls for each checkpoint at $k=24$. In the extended validations, we also checked for the smallest, middle and largest retained Ritz modes for each pencil against the corresponding ambient operators. For a projected eigenvalue $\mu$ and its Ritz vector $w$, lifted back to the parameter space, we state the regularized residual as
\[
 \frac{\|Hw-\mu(Mw+\rho w)\|_2}
      {\|Hw\|_2+|\mu|\,\|Mw+\rho w\|_2+10^{-30}},
 \qquad M\in\{G,D\}.
\]
In the extended validations, we calculated the maximum residual over the three checked Ritz modes for each pencil. For the matched CIFAR-10 rerun we have retained the ambient basis actions $HQ$ and $GQ$ and then we have lifted every projected eigenvector back to the parameter space. We then evaluated the same normalized residual separately for $M=G,D,bD$ using all the 24 modes for each seed.

To perform the scale control on the CIFAR-10 dataset, we have reconstructed the $k=24$ basis at each of the three reference checkpoints using the same 2048 clean training inputs. We have defined $A=U^\top GU$, $E=U^\top DU$, and $R=U^\top HU$ for $U=Q_{24}V$, and then fitted the scalar $b=\langle A,E\rangle_F/\|E\|_F^2$. We then solved the three generalized eigenvalue problems with $R$ as the numerator and $A+\rho I$, $E+\rho I$, and $bE+\rho I$ as the denominators respectively. The scalar $b$ was fitted separately for each retained subspace to minimize the matrix approximation error before adding the ridge.

Next, we calculated $g_i=U^\top\nabla\ell_i$ for each of the observed examples and then fitted the scalar $c=\langle S,A\rangle_F/\|A\|_F^2$ where $S=N^{-1}\sum_i(g_i-\bar g)(g_i-\bar g)^\top$ is the centered covariance of the projected loss gradients. We then calculated the relative residual $\|S-cA\|_F/\|S\|_F$.

\subsection{Layerwise rescaling}
For the rescaling control experiments, we used 256 clean training images from the reference MNIST MLP at seed 0. We multiplied the weights and biases of the first layer by $\alpha$ and divided the weights of the second layer by $\alpha$ after which we recomputed the Fisher diagonal and tested the transformed operator actions using a single direction. For the Hessian diagonal, we used a baseline estimate that was obtained with 16 probes and transported it using the squared inverse coordinate scales.

For the main masked statistic, we used the threshold $f_j>10^{-6}$ at each checkpoint. However, for the rescaling control we fixed the baseline support specified in Table~\ref{tab:exact_rescale} so that the selected coordinates remained the same across different scales. The diagonal sums used an absolute damping parameter $\lambda$ in parameter coordinate, whereas the projected pencils used a relative ridge $\rho=10^{-8}g_{\max}$ that was determined by the projected Fisher spectrum.

\paragraph{Use of generative AI.}
The authors used GPT-6.2 Astra Medium (OpenAI) for coding assistance and to debug errors.

\section{Results and Discussion}
\label{sec:results}
\subsection{Effect of Mini-Batch Size}
To examine the effect of mini-batch size on the diagonal statistic we used Eq.~\eqref{eq:diag_ref} as the exact reference and this same reference was also applied to the optimizer and damping comparisons. At zero damping, the exact diagonal sum over the positive support is $\sum_{j:f_j>0}H_{jj}/f_j=\#\{j:f_j>0\}$. When we apply the experimental mask, this sum becomes equal to the number of coordinates satisfying $f_j>10^{-6}$. As for positive damping each of the coordinate contributes $f_j/(f_j+\lambda)$ which means that changes in the exact sum depend on the Fisher entries relative to the damping scale. However, the estimates obtained using the probes also contain finite-sample estimation error.

\begin{table*}[!t]
\centering
\scriptsize
\caption{Final-epoch metrics under SGD with learning rate $0.01$, for three seeds per setting. The model is an MLP on MNIST and a TinyCNN on CIFAR-10.}
\label{tab:results_batch}

\resizebox{\textwidth}{!}{%
\begin{tabular}{@{}lrrrrrrrr@{}}
\toprule
Dataset & $B$ & $n$ & Test acc. & $S_E$ &
$\mathrm{tr}(G)$ &
$S_{\mathrm{diag}}(10^{-8})$ &
$S_{\mathrm{diag}}(10^{-3})$ &
$S_{\mathrm{diag}}(10^{-8})/d$ \\
\midrule

CIFAR-10 & 32 & 3 &
$0.7665\pm0.0093$ &
$312.8\pm5.4$ &
$317.1\pm11$ &
$1.192\times10^{6}\pm3.2\times10^{5}$ &
$1.276\times10^{5}\pm1.7\times10^{3}$ &
$1.113\pm0.3$ \\

CIFAR-10 & 128 & 3 &
$0.8075\pm0.0054$ &
$682\pm46$ &
$679.4\pm37$ &
$9.453\times10^{5}\pm1.2\times10^{5}$ &
$2.67\times10^{5}\pm9.8\times10^{3}$ &
$0.8828\pm0.12$ \\

CIFAR-10 & 512 & 3 &
$0.7687\pm0.0043$ &
$1441\pm63$ &
$1397\pm57$ &
$1.22\times10^{6}\pm1.8\times10^{5}$ &
$4.1\times10^{5}\pm2.1\times10^{4}$ &
$1.14\pm0.17$ \\

MNIST & 32 & 3 &
$0.9852\pm0.0004$ &
$1.07\pm0.13$ &
$1.097\pm0.13$ &
$2.551\times10^{5}\pm1.1\times10^{4}$ &
$1049\pm1.3\times10^{2}$ &
$0.9473\pm0.039$ \\

MNIST & 128 & 3 &
$0.9813\pm0.0005$ &
$26.29\pm0.33$ &
$27.25\pm0.64$ &
$2.543\times10^{5}\pm8.7\times10^{3}$ &
$2.008\times10^{4}\pm3.4\times10^{2}$ &
$0.9441\pm0.032$ \\

MNIST & 512 & 3 &
$0.977\pm0.00062$ &
$134\pm2.8$ &
$137.2\pm0.99$ &
$2.73\times10^{5}\pm3.5\times10^{4}$ &
$6.124\times10^{4}\pm1\times10^{3}$ &
$1.014\pm0.13$ \\

\bottomrule
\end{tabular}%
}

\par\vspace{2pt}
{\footnotesize Accuracy is a fraction (not a percentage);
$S_{\mathrm{diag}}$ is damping-dependent.}

\end{table*}

For the SGD evaluation with a learning rate of $0.01$ the MNIST dataset showed a decrease in test accuracy as the mini-batch size increased from $0.9852\pm0.0004$ at $B=32$ to $0.9813\pm0.0005$ at $B=128$ and $0.9770\pm0.00062$ at $B=512$. However, for CIFAR-10 the highest test accuracy was obtained at $B=128$ ($0.8075\pm0.0054$) compared to $0.7665\pm0.0093$ at $B=32$ and $0.7687\pm0.0043$ at $B=512$. Although the final-epoch Euclidean trace estimate $S_E$ increased with batch size for both architectures the test accuracy did not follow the same trend across the two datasets.

\subsection{Learning-Rate Sensitivity}

\begin{table*}[!t]
\centering
\scriptsize
\caption{Final-epoch learning-rate sweep for SGD at batch size $B=128$.}
\label{tab:results_lr}

\resizebox{\textwidth}{!}{%
\begin{tabular}{@{}lrrrrrrrr@{}}
\toprule
Dataset & LR & $n$ & Test acc. & Train loss & $S_E$ &
$S_{\mathrm{diag}}(10^{-8})$ &
$S_{\mathrm{diag}}(10^{-3})$ & $\gamma_B$ \\
\midrule

CIFAR-10 & 0.001 & 1 & $0.7174$ & $0.8469$ &
$2064$ & $1.361\times 10^{6}$ &
$5.293\times 10^{5}$ & $0.263$ \\

CIFAR-10 & 0.01 & 3 &
$0.8075\pm0.0054$ &
$0.4653\pm0.0087$ &
$682\pm46$ &
$9.453\times 10^{5}\pm1.2\times 10^{5}$ &
$2.67\times 10^{5}\pm9.8\times 10^{3}$ &
$0.2554\pm0.017$ \\

CIFAR-10 & 0.05 & 1 & $0.7516$ & $0.6843$ &
$266$ & $7.198\times 10^{5}$ &
$1.07\times 10^{5}$ & $0.5027$ \\

CIFAR-10 & 0.1 & 1 & $0.6085$ & $1.174$ &
$178.8$ & $-3.342\times 10^{5}$ &
$5.602\times 10^{4}$ & $0.5285$ \\

MNIST & 0.001 & 1 & $0.9678$ & $0.09412$ &
$175.2$ & $2.495\times 10^{5}$ &
$6.842\times 10^{4}$ & $0.4093$ \\

MNIST & 0.01 & 3 &
$0.9813\pm0.0005$ &
$0.001719\pm4\times 10^{-5}$ &
$26.29\pm0.33$ &
$2.543\times 10^{5}\pm8.7\times 10^{3}$ &
$2.008\times 10^{4}\pm3.4\times 10^{2}$ &
$0.912\pm0.043$ \\

MNIST & 0.05 & 1 & $0.9855$ &
$6.383\times 10^{-5}$ &
$0.592$ & $2.638\times 10^{5}$ &
$585.1$ & $0.9964$ \\

MNIST & 0.1 & 1 & $0.9762$ & $0.01672$ &
$11.2$ & $2.174\times 10^{4}$ &
$7843$ & $2.32$ \\

\bottomrule
\end{tabular}%
}

\par\vspace{2pt}
{\footnotesize Only the $\eta=0.01$ setting has three seeds. Single-seed settings are descriptive and do not support between-seed comparisons. The CIFAR-10 training loss was measured on augmented training batches.}

\end{table*}

We use $\eta=0.01$ as our reference setting for the three-seed experiments which yielded a test accuracy of $0.9813\pm0.0005$ for MNIST and $0.8075\pm0.0054$ for CIFAR-10. For the other learning-rate settings we ran the experiments using only one seed. Here we got a test accuracy of $0.9855$ with $S_E=0.592$ for $\eta=0.05$ on MNIST while for CIFAR-10 the $\eta=0.1$ experiment yielded a test accuracy of $0.6085$ and a diagonal trace estimate of $S_{\mathrm{diag}}(10^{-8})=-3.342\times10^5$.

In this case, for CIFAR-10 the standard error of the estimate is $1.076\times10^6$ over three groups of probes. This is approximately 3.2 times the magnitude of the estimate and in addition, the fact that we have $726640$ coordinates for which $f_j\ge10^{-8}$ yields a guaranteed lower bound of $T(10^{-8})\ge363320$. That is, the exact sum must be at least $363320$ since each of the 726640 terms is guaranteed to be at least $1/2$ in this case. Therefore, the negative diagonal trace estimate falls below this guaranteed lower bound and should not be interpreted as evidence of negative diagonal curvature given the large standard error of the estimate. The differences in training outcomes observed across learning rates should therefore not be attributed to sharpness alone since the alternative learning-rate settings were evaluated using only a single seed.

\begin{figure}[htbp]
    \centering
    \includegraphics[width=\linewidth]{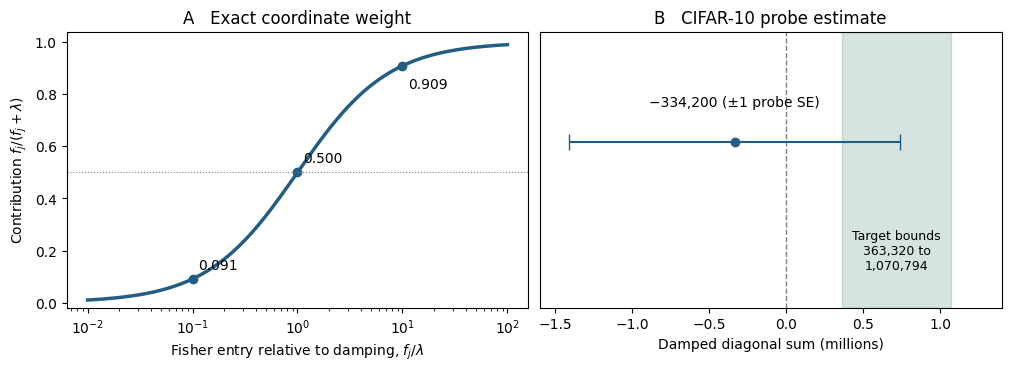}
    \caption{Damping and probe estimation on CIFAR-10 at learning rate $\eta=0.1$ and damping $\lambda=10^{-8}$. Panel A shows the coordinate weight $f_j/(f_j+\lambda)$. Each of the $726{,}640$ coordinates with $f_j\geq\lambda$ contributes at least $1/2$, giving the lower bound $T(10^{-8})\geq363{,}320$. In panel B, the point marks the probe estimate of $-334{,}200$, and the whisker extends one probe standard error ($1{,}076{,}000$) on either side. The shaded region shows the deterministic bounds $363{,}320\leq T(10^{-8})\leq1{,}070{,}794$.}
    \label{fig:probe_estimate}
\end{figure}

Figure~\ref{fig:probe_estimate} shows how the coordinate weights give a lower bound on the exact damped diagonal sum and where the CIFAR-10 probe estimate falls relative to that bound.

\subsection{Optimizer Comparison}

\begin{table*}[!t]
\centering
\scriptsize
\caption{Comparison of Adam ($\eta=10^{-3}$) and SGD ($\eta=10^{-2}$), both with batch size $128$ and three training seeds.}
\label{tab:results_optimizer}

\resizebox{\textwidth}{!}{%
\begin{tabular}{@{}lrrrrrrrr@{}}
\toprule
Dataset & Optimizer & LR & $n$ & Test acc. & $S_E$ &
$S_{\mathrm{diag}}(10^{-8})$ &
$S_{\mathrm{diag}}(10^{-3})$ & $\gamma_B$ \\
\midrule

CIFAR-10 & Adam & 0.001 & 3 &
$0.795\pm0.0056$ &
$1037\pm82$ &
$4.387\times 10^{5}\pm2.5\times 10^{4}$ &
$3.829\times 10^{4}\pm8.8\times 10^{2}$ &
$0.2016\pm0.063$ \\

CIFAR-10 & SGD & 0.01 & 3 &
$0.8075\pm0.0054$ &
$682\pm46$ &
$9.453\times 10^{5}\pm1.2\times 10^{5}$ &
$2.67\times 10^{5}\pm9.8\times 10^{3}$ &
$0.2554\pm0.017$ \\

MNIST & Adam & 0.001 & 3 &
$0.9767\pm0.0013$ &
$17.45\pm2.6$ &
$2.23\times 10^{5}\pm4.1\times 10^{4}$ &
$9977\pm1.3\times 10^{3}$ &
$1.425\pm0.65$ \\

MNIST & SGD & 0.01 & 3 &
$0.9813\pm0.0005$ &
$26.29\pm0.33$ &
$2.543\times 10^{5}\pm8.7\times 10^{3}$ &
$2.008\times 10^{4}\pm3.4\times 10^{2}$ &
$0.912\pm0.043$ \\

\bottomrule
\end{tabular}%
}

\end{table*}

When comparing SGD and Adam (Table~\ref{tab:results_optimizer}), we observed that SGD yielded a higher average test accuracy than Adam at the learning rates tested for both MNIST ($0.9813$ and $0.9767$) and CIFAR-10 ($0.8075$ and $0.7950$), for SGD and Adam, respectively. However, the Euclidean trace estimate $S_E$ did not follow the same ordering across the two datasets. In the case of MNIST, Adam had a lower $S_E$ ($17.45\pm2.6$) than SGD ($26.29\pm0.33$). For CIFAR-10, however, Adam had a higher $S_E$ ($1037\pm82$) than SGD ($682\pm46$). As these comparisons were made using the selected learning rates, the results do not establish that either optimizer consistently produces lower Euclidean sharpness or better generalization.

\subsection{Damping Dependence of the Diagonal Fisher Estimator}

\begin{table*}[!t]
\centering
\scriptsize
\caption{Damping sweep for the reference SGD configuration ($B=128$, $\eta=0.01$), with three seeds.}
\label{tab:results_damping}

\resizebox{\textwidth}{!}{%
\begin{tabular}{@{}lrrrrrrr@{}}
\toprule
Dataset & $\lambda$ & $n$ &
$S_{\mathrm{diag}}(\lambda)$ &
$S_{\Sigma}(\lambda)$ &
$S_{\mathrm{diag}}/S_E$ &
$\Pr(G_{ii}<\lambda)$ &
Damped share \\
\midrule

CIFAR-10 & $10^{-3}$ & 3 &
$2.67\times 10^{5}\pm9.8\times 10^{3}$ &
$6.239\times 10^{5}\pm3.7\times 10^{4}$ &
$392.1\pm13$ &
$0.8968\pm0.0078$ &
$0.7351\pm0.018$ \\

CIFAR-10 & $10^{-4}$ & 3 &
$7.051\times 10^{5}\pm1.7\times 10^{4}$ &
$5.036\times 10^{6}\pm2.5\times 10^{5}$ &
$1036\pm50$ &
$0.2271\pm0.0083$ &
$0.09106\pm0.00071$ \\

CIFAR-10 & $10^{-6}$ & 3 &
$1.041\times 10^{6}\pm2.5\times 10^{4}$ &
$1.089\times 10^{8}\pm2.2\times 10^{6}$ &
$1531\pm1.1\times 10^{2}$ &
$0.01797\pm0.0043$ &
$0.002757\pm0.0082$ \\

CIFAR-10 & $10^{-8}$ & 3 &
$9.453\times 10^{5}\pm1.2\times 10^{5}$ &
$2.3\times 10^{8}\pm8\times 10^{6}$ &
$1395\pm2.5\times 10^{2}$ &
$0.0073\pm0.0016$ &
$-0.085\pm0.12$ \\

MNIST & $10^{-3}$ & 3 &
$2.008\times 10^{4}\pm3.4\times 10^{2}$ &
$2.629\times 10^{4}\pm3.3\times 10^{2}$ &
$763.7\pm9.5$ &
$0.9945\pm0.00043$ &
$0.9605\pm0.0096$ \\

MNIST & $10^{-4}$ & 3 &
$8.866\times 10^{4}\pm1.7\times 10^{3}$ &
$2.622\times 10^{5}\pm3.3\times 10^{3}$ &
$3372\pm80$ &
$0.7358\pm0.0068$ &
$0.4637\pm0.01$ \\

MNIST & $10^{-6}$ & 3 &
$2.418\times 10^{5}\pm1\times 10^{4}$ &
$2.256\times 10^{7}\pm6.9\times 10^{5}$ &
$9200\pm5\times 10^{2}$ &
$0.0297\pm0.0068$ &
$0.005158\pm0.0095$ \\

MNIST & $10^{-8}$ & 3 &
$2.543\times 10^{5}\pm8.7\times 10^{3}$ &
$4.701\times 10^{8}\pm5.2\times 10^{7}$ &
$9674\pm4.5\times 10^{2}$ &
$0.00438\pm0.00032$ &
$0.003944\pm0.003$ \\

\bottomrule
\end{tabular}%
}

\par\vspace{2pt}
{\footnotesize The damped contribution is the fraction of the signed $S_{\mathrm{diag}}$ sum contributed by coordinates with $G_{ii}<\lambda$; it is not a probability. $S_{\Sigma}$ uses the measured mini-batch gradient-noise covariance diagonal instead of the Fisher diagonal.}

\end{table*}

When examining the effect of damping we have observed that the regularized diagonal trace estimate $S_{\mathrm{diag}}$ depends strongly on the choice of $\lambda$. When we evaluated at $B=128$ we observed that increasing the $\lambda$ value from $10^{-8}$ to $10^{-3}$ reduced the mean $S_{\mathrm{diag}}$ from $2.543\times10^5$ to $2.008\times10^4$ for MNIST and from $9.453\times10^5$ to $2.670\times10^5$ for CIFAR-10. At $\lambda=10^{-3}$, approximately $99.45\%$ of the Fisher diagonal entries for MNIST and $89.68\%$ for CIFAR-10 had values that were below the damping threshold (see Table~\ref{tab:results_damping}). These results show that the numerical scale of $S_{\mathrm{diag}}$ is sensitive to the choice of regularization and therefore the interpretations based on undamped or nearly undamped estimates require care.

We also observed that damping affected the ordering of the mean $S_{\mathrm{diag}}$ values for CIFAR-10 across different mini-batch sizes which is shown in Table~\ref{tab:results_batch}. At $\lambda=10^{-3}$, the mean estimates increased with mini-batch size whereas at $\lambda=10^{-8}$, the lowest mean was observed at $B=128$.

\subsection{Gradient-Noise Covariance and Fisher Alignment}
\label{sec:covariance}
Let $s=\widehat{\operatorname{diag}(C_B)}$ be the measured variance vector of the batch-mean gradients and $f$ be the class-summed model Fisher diagonal. The relative discrepancy and the fitted scale can be represented by
\begin{equation}
 \gamma_B=\frac{\lVert s-f/B\rVert_2}{\lVert f/B\rVert_2},
 \qquad \hat c=\frac{s^\top f}{f^\top f}.
\end{equation}
In Table~\ref{tab:results_covariance} we have reported the raw batch scale $B\hat c$. In our study the sampled and empirical discrepancies use the sampled label model Fisher diagonal and the observed label gradient second moment instead of $f$ respectively. After that at each checkpoint we then reinitialize the label sampling generator with seed 1234 and then drew one class per input from the current predictive distribution. We then averaged the squared per-example gradients for these labels to obtain the sampled Fisher diagonal.

To estimate the batch-gradient covariance we sampled each diagnostic batch without replacement from a fixed pool of $N=4096$ images for MNIST and $N=2048$ images for CIFAR-10. 

Let $v$ denote the centered per-example gradient variance vector calculated using divisor $N$. Since sampling was performed without replacement we used the finite-population reference $t=(N-B)v/[(N-1)B]$ and then checked the covariance estimator using the relative discrepancy $\lVert s-t\rVert_2/\lVert t\rVert_2$. Under the assumption $v=cf$, the population batch covariance diagonal becomes $c(N-B)f/[(N-1)B]$. We estimated the variance of the batch-mean gradients around their sample mean using divisor $K$. Under the assumption $v=cf$ and independent diagnostic-batch sampling the expected fitted scale is denoted by
\begin{equation}
 B\,\mathbb E[\hat c]=\frac{K-1}{K}\frac{N-B}{N-1}c,
 \qquad
 \hat c_{\mathrm{per\,example}}=
 \frac{K}{K-1}\frac{N-1}{N-B}\,B\hat c
 \quad(B<N).
\end{equation}
The discrepancy $\gamma_B$ measures departure from the unit-scale reference $f/B$. The cosine measures directional agreement, and $\hat c_{\mathrm{per\,example}}$ estimates the proportionality scale after both sampling corrections.

\begin{table*}[!t]
\centering
\scriptsize
\caption{Diagonal covariance--Fisher diagnostics for SGD with learning rate $0.01$ at the final epoch.}
\label{tab:results_covariance}

\resizebox{\textwidth}{!}{%
\begin{tabular}{@{}lrrrrrrrrr@{}}
\toprule
Dataset & $B$ & $n$ &
$\gamma_B^{\mathrm{exact}}$ &
$\gamma_B^{\mathrm{samp}}$ &
$\gamma_B^{\mathrm{emp}}$ &
Estimator check &
\shortstack{Raw batch scale\\$B\hat c$} &
Cosine &
\shortstack{Batch excess\\kurtosis} \\
\midrule

CIFAR-10 & 32 & 3 &
$0.4736\pm0.09$ &
$0.5044\pm0.046$ &
$0.2662\pm0.0096$ &
$0.271\pm0.015$ &
$1.155\pm0.09$ &
$0.9334\pm0.01$ &
$36.08\pm0.48$ \\

CIFAR-10 & 128 & 3 &
$0.2554\pm0.017$ &
$0.3158\pm0.011$ &
$0.1781\pm0.012$ &
$0.1589\pm0.0033$ &
$0.8385\pm0.0075$ &
$0.9732\pm0.0045$ &
$2.728\pm0.53$ \\

CIFAR-10 & 512 & 3 &
$0.4129\pm0.0018$ &
$0.4157\pm0.0086$ &
$0.3094\pm0.0075$ &
$0.1445\pm0.017$ &
$0.6026\pm0.0046$ &
$0.9831\pm0.0027$ &
$-0.1054\pm0.033$ \\

MNIST & 32 & 3 &
$0.9942\pm0.0023$ &
$0.4623\pm0.057$\textsuperscript{$\dagger$} &
$0.4623\pm0.057$\textsuperscript{$\dagger$} &
$0.4607\pm0.059$ &
$0.005844\pm0.0023$ &
$0.8017\pm0.034$ &
$33.16\pm6.7$ \\

MNIST & 128 & 3 &
$0.912\pm0.043$ &
$0.9718\pm0.011$ &
$0.1563\pm0.016$ &
$0.1442\pm0.025$ &
$0.09825\pm0.056$ &
$0.76\pm0.17$ &
$5.401\pm0.5$ \\

MNIST & 512 & 3 &
$0.6565\pm0.035$ &
$0.6806\pm0.023$ &
$0.1691\pm0.012$ &
$0.09565\pm0.0066$ &
$0.3537\pm0.037$ &
$0.9513\pm0.00026$ &
$0.3273\pm0.11$ \\

\bottomrule
\end{tabular}%
}

\par\vspace{2pt}
{\footnotesize $^{\dagger}$The sampled-label and observed-label discrepancies coincide to saved precision for all three MNIST seeds at $B=32$. The cause is unresolved and we exclude this pair from the estimator comparison. The relative discrepancy $\gamma_B$ compares $\operatorname{diag}(C_B)$ with $\operatorname{diag}(G)/B$, not the full covariance tensors and not the SDE diffusion $\eta C/B$.}

\end{table*}

When we used the exact class-summed Fisher diagonal, the relative diagonal discrepancy $\gamma_B$ showed a range between $0.2554\pm0.017$ and $0.4736\pm0.09$ for the CIFAR-10 batch sizes and a range of $0.6565\pm0.035$ to $0.9942\pm0.0023$ for MNIST. 
Furthermore, for MNIST at $B=32$, the sampled-label and observed-label discrepancy fields are identical to saved precision on every seed. Even then the cause remains unresolved so we exclude this row when assessing agreement between the two estimators. The cosine between the diagonal covariance and Fisher vectors remained positive but it is important to note that a high cosine does not imply equality of their scale or entries. The batch-gradient excess kurtosis estimates also changed considerably with batch size, as we have shown in Table~\ref{tab:results_covariance}. These diagnostics compare diagonal entries. The projected comparison below also includes off-diagonal terms.

\subsection{Masked Diagonal Fisher Estimator and Probe Uncertainty}

\begin{table*}[!t]
\centering
\scriptsize
\caption{Masked diagonal Fisher estimates and probe diagnostics for SGD with learning rate $0.01$.}
\label{tab:results_mask}

\resizebox{\textwidth}{!}{%
\begin{tabular}{@{}lrrrrrr@{}}
\toprule
Dataset & $B$ & $n$ &
$S_{\mathrm{diag},\mathrm{mask}}$ &
Active fraction &
$S_E$ probe SE &
$S_E/\mathrm{tr}(G)$ \\
\midrule

CIFAR-10 & 32 & 3 &
$1.005\times 10^{6}\pm1.1\times 10^{4}$ &
$0.9253\pm0.0092$ &
$3.978\pm2.8$ &
$0.9871\pm0.018$ \\

CIFAR-10 & 128 & 3 &
$1.054\times 10^{6}\pm2.3\times 10^{4}$ &
$0.982\pm0.0043$ &
$11.9\pm3.5$ &
$1.003\pm0.012$ \\

CIFAR-10 & 512 & 3 &
$1.071\times 10^{6}\pm5.5\times 10^{4}$ &
$0.9798\pm0.0074$ &
$24.28\pm27$ &
$1.031\pm0.0043$ \\

MNIST & 32 & 3 &
$1.587\times 10^{5}\pm1.1\times 10^{4}$ &
$0.6121\pm0.032$ &
$0.02394\pm0.0049$ &
$0.9755\pm0.028$ \\

MNIST & 128 & 3 &
$2.51\times 10^{5}\pm1.3\times 10^{4}$ &
$0.9703\pm0.0068$ &
$0.4825\pm0.034$ &
$0.9651\pm0.011$ \\

MNIST & 512 & 3 &
$2.56\times 10^{5}\pm1.8\times 10^{4}$ &
$0.98\pm0.0016$ &
$3.067\pm1$ &
$0.9771\pm0.013$ \\

\bottomrule
\end{tabular}%
}

\par\vspace{2pt}
{\footnotesize The reported probe SE is the within-run estimator standard error averaged over seeds; the table values themselves are mean $\pm$ across-seed SD.}

\end{table*}

We know that for matched inputs summing $H_{jj}=f_j$ gives exactly $\operatorname{tr}(H)=\operatorname{tr}(G)$. The probe estimate $S_E$ therefore targets a ratio of one when divided by $\operatorname{tr}(G)>0$. The near-one ratios across the six settings measures trace-estimator accuracy and the off-diagonal discrepancies are invisible to this check. We have reported the active coordinate fractions and probe standard errors in Table~\ref{tab:results_mask} to distinguish truncation and estimator uncertainty from across-seed variability.

\subsection{Clean Train--Test Generalization Gaps}
For the post-hoc gap analysis in Table~\ref{tab:results_gap}, we have evaluated the training and test cross-entropies using the same non-augmented evaluation transform. This is quite different from the augmented batch training loss analysis as shown in Table~\ref{tab:results_lr}. Its important to note that we have taken the clean loss gap as the test loss minus clean training loss.

\begin{table}[!t]
\centering
\scriptsize
\caption{Post-hoc clean training and held-out test cross-entropies, with train--test loss gaps. All shown configurations have three seeds.}
\label{tab:results_gap}
\begin{tabular}{lrrrrrrr}
\toprule
Dataset & Optimizer & $B$ & $n$ & Train CE & Test CE & Loss gap & Test acc. \\
\midrule
CIFAR-10 & Adam & 128 & 3 & $0.4282\pm 0.0200$ & $0.6129\pm 0.0175$ & $0.1847\pm 0.0030$ & $0.7950\pm 0.0056$ \\
CIFAR-10 & SGD & 32 & 3 & $0.4892\pm 0.0227$ & $0.7215\pm 0.0269$ & $0.2323\pm 0.0045$ & $0.7665\pm 0.0093$ \\
CIFAR-10 & SGD & 128 & 3 & $0.3588\pm 0.0185$ & $0.5824\pm 0.0103$ & $0.2236\pm 0.0178$ & $0.8075\pm 0.0054$ \\
CIFAR-10 & SGD & 512 & 3 & $0.5639\pm 0.0052$ & $0.6756\pm 0.0096$ & $0.1118\pm 0.0082$ & $0.7687\pm 0.0043$ \\
MNIST & Adam & 128 & 3 & $0.0143\pm 0.0028$ & $0.1218\pm 0.0139$ & $0.1075\pm 0.0117$ & $0.9767\pm 0.0013$ \\
MNIST & SGD & 32 & 3 & $0.0001\pm 0.0000$ & $0.0770\pm 0.0015$ & $0.0769\pm 0.0015$ & $0.9852\pm 0.0004$ \\
MNIST & SGD & 128 & 3 & $0.0017\pm 0.0000$ & $0.0687\pm 0.0013$ & $0.0670\pm 0.0013$ & $0.9813\pm 0.0005$ \\
MNIST & SGD & 512 & 3 & $0.0336\pm 0.0010$ & $0.0712\pm 0.0010$ & $0.0376\pm 0.0017$ & $0.9770\pm 0.0006$ \\
\bottomrule
\end{tabular}%
\par\vspace{2pt}{\footnotesize Train and test cross-entropies were measured with a common deterministic evaluation transform.}
\end{table}

When we evaluated SGD at $B=128$ we observed a clean loss gap of $0.066962\pm0.001334$ for MNIST and $0.223574\pm0.017771$ for CIFAR-10. We also observed that the loss gap varied with batch size and optimizer. However, these measurements only described the differences across the evaluated configurations. To establish whether the curvature measured by the diagonal Fisher estimator has a causal effect on generalization or if a separate intervention would be required. For MNIST, when we increased $B$ from 32 to 512 the mean loss gap decreased from $0.0769$ to $0.0376$. At the same time the clean training cross-entropy increased from $0.0001$ to $0.0336$, while the mean test accuracy decreased from $0.9852$ to $0.9770$.

\subsection{Layerwise Reparameterization Check}

We repeated the rescaling check on the seed-0 of the MNIST checkpoint using both \texttt{float32} and \texttt{float64} with the same weights and the same 256 input images and a normalized Gaussian test direction $v$ for the seed 2026. For each precision, we calculated the operator actions by accumulating eight successive chunks of 32 images in pool order and then dividing the sum by 256. We then compared the rescaled outputs with their corresponding baseline outputs. After that we converted both outputs to \texttt{float64} before calculating the differences and residuals. At the non-power-of-two scales $\alpha=0.7$ and $3$ we observed nonzero residuals in both precisions which is reported in Table~\ref{tab:rescale_checks}.

For these two scales, the maximum relative operator residuals were of the order $10^{-6}$ in \texttt{float32} and $10^{-15}$ for \texttt{float64} which is consistent with floating-point rounding. However, for $\alpha\in\{0.5,1,2,4\}$, the measured residuals were zero in both precisions and this is particularly important because scaling a binary floating-point number by a power of two is exact when the result remains within the normal representable range. Therefore, we can conclude that these scales provide a weaker numerical check compared with the two non-power-of-two controls. In this study, we also checked the baseline norms to ensure that the residuals were not affected by the denominator floor of $10^{-30}$. The smallest baseline norms across both precisions were approximately 0.01934 for the Fisher action, 0.01965 for the Hessian action and 484.14 for the logits.

We further verified that the rescaling was applied by comparing each parameter tensor with its baseline. At $\alpha=1$ all the parameter changes were zero. For every other tested scale we have multiplied the first-layer weights and biases by $\alpha$ and then divided the second-layer weights by $\alpha$. At $\alpha=0.7$, the maximum absolute weight changes were 0.06301 for the first layer and 0.08831 for the second layer. These values represent the maximum changes across all weights in each layer and both precisions. This in turn confirms that the zero residuals at the nonidentity power-of-two scales were observed even after the weights had changed. However, these exact zero residuals are specific to the evaluated checkpoint, input pool, direction and implementation.

\begin{table}[!t]
\centering\small
\caption{Rescaling residuals for the seed-0 MNIST MLP. Each column reports its maximum over the main scales $\{0.5,1,2,4\}$ or the control scales $\{0.7,3\}$. For logits, $r$ is the difference across inputs and classes. For $M\in\{G,H\}$, $r=J_\alpha^\top M_\alpha J_\alpha v-M_1v$. The columns give $\|r\|_\infty$ and $\|r\|_2/(\|b\|_2+10^{-30})$, where $b$ is the corresponding baseline output.}
\label{tab:rescale_checks}
\begin{tabular}{llrrrr}\toprule
& & \multicolumn{2}{c}{\texttt{float32}} & \multicolumn{2}{c}{\texttt{float64}} \\
Scales & Quantity & Max. absolute & Relative $L_2$ & Max. absolute & Relative $L_2$ \\ \midrule
Main & Logits & 0 & 0 & 0 & 0 \\
Main & Fisher action & 0 & 0 & 0 & 0 \\
Main & Hessian action & 0 & 0 & 0 & 0 \\ \midrule
Control & Logits & $9.5367\times 10^{-6}$ & $2.2826\times 10^{-7}$ & $2.8422\times 10^{-14}$ & $6.9152\times 10^{-16}$ \\
Control & Fisher action & $1.0477\times 10^{-9}$ & $1.5816\times 10^{-6}$ & $3.7405\times 10^{-18}$ & $4.4214\times 10^{-15}$ \\
Control & Hessian action & $9.4587\times 10^{-10}$ & $1.5069\times 10^{-6}$ & $2.4937\times 10^{-18}$ & $3.8448\times 10^{-15}$ \\
\bottomrule\end{tabular}
\end{table}

When we compared the original 16-probe estimate with its exact fixed mask target we have observed that the estimate was substantially higher. Since we transported the same noisy numerator to each rescaling factor this specific error got carried into every row. As such, for $\alpha=0.5,1,2$, the probe estimates for $\lambda=10^{-8}$ exceeded $d=269322$ which is the upper bound for the exact target so its not logical to use these noise-dominated estimates as an evidence for invariance. Therefore, instead of relying on these noisy estimates we used the class-summed Fisher diagonal to calculate the exact targets which are reported in Table~\ref{tab:exact_rescale}.

As shown in Eq.~\eqref{eq:diag_ref} each active coordinate contributes one to the exact undamped ratio, giving a total of 268513 for the original baseline mask and 268514 for the recomputed baseline mask. As for the fixed-mask counts in Table~\ref{tab:exact_rescale} we used the recomputed baseline support and kept it unchanged at every scale.  However, when $\lambda$ is fixed and positive, rescaling changes the Fisher diagonal entries and therefore their contributions $f_j/(f_j+\lambda)$. At $\lambda=10^{-3}$ increasing the $\alpha$ value from 1 to 2 reduced the exact sum from 22449.72 to 17953.85 even though the logits remained unchanged. This shows that the damped target is not invariant under the tested function-preserving rescaling.

\begin{table*}[!t]
\centering

\begin{minipage}[t]{0.47\textwidth}
\vspace{0pt}
\centering
\scriptsize

\caption{Exact MNIST diagonal targets from the repeat evaluation ($d=269322$). The fixed mask retains baseline entries with $f_j>\max(10^{-12},10^{-10}\max_l f_l)$ at $\alpha=1$. Both damped sums use all $d$ coordinates at each scale respectively.}
\label{tab:exact_rescale}

\vspace{3pt}

\resizebox{\linewidth}{!}{%
\begin{tabular}{@{}rrrr@{}}
\toprule
$\alpha$ & Fixed-mask count & $T(10^{-8})$ & $T(10^{-3})$ \\
\midrule
0.5 & 268514 & 265195.35 & 44310.97 \\
1   & 268514 & 266063.28 & 22449.72 \\
2   & 268514 & 266211.78 & 17953.85 \\
4   & 268514 & 265238.07 & 25403.27 \\
\bottomrule
\end{tabular}%
}

\end{minipage}
\hfill
\begin{minipage}[t]{0.51\textwidth}
\vspace{0pt}
\centering
\scriptsize

\caption{Masked diagonal calibration at the final SGD checkpoints. The third column gives the mean exact active count rounded to the nearest integer. The final columns give the signed estimated sum minus the exact count on each seed, rounded to whole coordinates.}
\label{tab:masked_pairs}

\vspace{3pt}

\resizebox{\linewidth}{!}{%
\begin{tabular}{@{}lrrrrr@{}}
\toprule
Dataset & $B$ & Mean count & Seed 0 & Seed 1 & Seed 2 \\
\midrule
CIFAR-10 & 32  & 990,823   & 20,318  & 13,572  & 8,491 \\
CIFAR-10 & 128 & 1,051,554 & 7,823   & 16,666  & -17,994 \\
CIFAR-10 & 512 & 1,049,165 & 65,985  & 28,356  & -27,981 \\
MNIST    & 32  & 164,848   & -3,608  & -9,311  & -5,438 \\
MNIST    & 128 & 261,324   & -6,958  & -25,500 & 1,503 \\
MNIST    & 512 & 263,937   & -14,132 & -22,476 & 12,886 \\
\bottomrule
\end{tabular}%
}

\end{minipage}

\end{table*}

\section{Why Empirical Values Differ from Theory}

In our study, the basin formula and the checkpoint measures are evaluating two different things. The theorem \ref{thm:main} is computing the stationary width of fluctuations around an isolated minimum for a diffusion of a locally linearized plain-SGD. The mass ratio also involves the height of the peaks in the stationary distribution which are unknown. In our experiments we are using SGD with momentum or Adam. We also do not perform any training time augmentation for the CIFAR-10 noise diagnostic. The diagonal cosine and the fitted scale are describing the gradient fluctuations that are measured from the clean pool. However, we cannot conclude that these quantities are indicative of whether or not the full Hessian and Fisher commute. Within each dataset, we ran the experiments for the same number of epochs, so the batch size affected the number of parameter updates. As a result, when we are comparing the models at the final epoch we are considering differences in optimization progress as well as the difference in the noise.

Even at a fixed checkpoint, the empirical diagonal statistic measures something different from the full generalized trace. As already shown in Eq.~\eqref{eq:diag_ref} the exact damped diagonal value acts as a continuous count of the coordinates, where those with $f_j \gg \lambda$ contribute approximately 1 and those with $f_j \ll \lambda$ contribute very little. In the undamped limit, the exact masked diagonal target gives the number of active coordinates retained by the mask. In our experiments, we compare each estimate with its corresponding exact masked target before aggregating the results across seeds in Table~\ref{tab:masked_pairs}. For MNIST with $B=32$, the mask omits around 39\% of the coordinates. This difference in support accounts for at least some of the discrepancy with the sums obtained from larger batches.

The archived counts also provide bounds on the exact damped target. We partition the Fisher entries using the four recorded damping thresholds. For a bin $[a,b)$ containing $m$ entries the monotonicity in $f$ bounds its contribution to $T(\lambda)$ between $ma/(a+\lambda)$ and $mb/(b+\lambda)$ with the upper bound approaching one per entry in the last bin. By summing these bounds at each checkpoint and then averaging across seeds we are able to obtain the results that are reported in Table~\ref{tab:damped_bounds}. At $\lambda=10^{-8}$, the reported CIFAR-10 probe mean of 945300 is at least approximately 110000 below the lower bound on the three-seed mean. Similarly, the MNIST probe mean of 254300 falls below its lower bound of 262843. These intervals in turn show the range of values that are allowed by the recorded bin counts but they should not be interpreted as confidence intervals.

For a Rademacher probe $z$, the coordinate estimate is given by the following equation, $z_j(Hz)_j=H_{jj}+\sum_{l\ne j}H_{jl}z_jz_l$. The off-diagonal terms cancel each other in expectation. However, if we divide a finite-probe estimate by a small $f_j+\lambda$ it can amplify the remaining error from these terms. This in turn explains how the signed estimate can exceed $d$ or fall below zero even though their exact target is bounded between zero and $d$. At $B=128$ on CIFAR-10, the mean estimate decreased from $1.041\times10^6$ to $9.453\times10^5$ when the damping was reduced from $10^{-6}$ to $10^{-8}$. However, the exact target at these same checkpoints can only increase as damping decreases. Therefore, this reversal indicates estimation error in the reported sweep. The unweighted trace estimate does not involve this division and therefore avoids the same amplification.

\section{Discrepancy Between the Full and Diagonal Fisher}

For fixed activation and pooling branches, the $H-G$ matrix can only have non-zero entries between layers and if we replace $G$ by $D$ we are also removing the off-diagonal elements both within and between layers. Even though $H_{jj}=G_{jj}$ equality alone does not determine the curvature along a multicoordinate direction $q$. This difference can be expressed as $q^\top Gq-q^\top Dq=\sum_{i\ne j} q_iG_{ij}q_j$. For a given Fisher-selected direction the contributions from these off diagonal terms can accumulate which can lead to a substantial difference in curvature. In \ref{tab:results_full_diag} we have examined this behavior to show this effect by using both denominators with the same projected Hessian.

\begin{figure}[htbp]
    \centering
    \includegraphics[width=\linewidth]{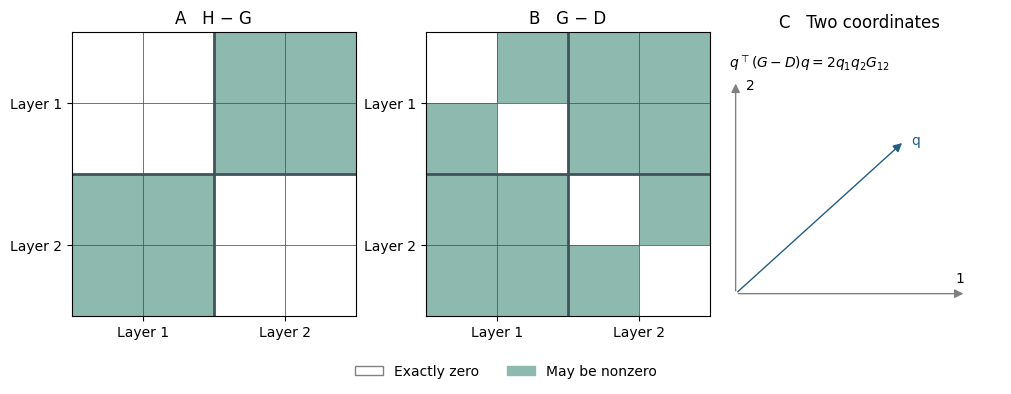}
    \caption{Block structure under fixed activation and pooling decisions for the architectures studied. White entries are exactly zero, while shaded entries may be nonzero. In panel A, the within-layer blocks of $H-G$ vanish, so differences can occur only between layers. In panel B, $G-D$ contains the off-diagonal Fisher entries discarded by diagonalization, including those within a layer. Panel C illustrates their contribution for a direction supported on two coordinates, where $q^\top(G-D)q=2q_1q_2G_{12}$.}
    \label{fig:fisher_block_structure}
\end{figure}

Figure~\ref{fig:fisher_block_structure} shows which entries are preserved by the within-layer Hessian--Fisher identity and which are discarded when the Fisher is diagonalized.

\begin{table}[!t]
\centering\small
\caption{Deterministic bounds on the three-seed mean exact damped diagonal target for the reference SGD runs ($B=128$, $\eta=0.01$). Bounds are rounded outward. Compare with the probe estimates in Table~\ref{tab:results_damping}.}
\label{tab:damped_bounds}
\begin{tabular}{lrrr}\toprule
Dataset & $\lambda$ & Lower bound & Upper bound \\ \midrule
CIFAR-10 & $10^{-8}$ & 1,054,975 & 1,066,743 \\
CIFAR-10 & $10^{-6}$ & 932,483 & 1,054,410 \\
CIFAR-10 & $10^{-4}$ & 461,222 & 874,503 \\
CIFAR-10 & $10^{-3}$ & 120,661 & 489,420 \\
MNIST & $10^{-8}$ & 262,843 & 268,645 \\
MNIST & $10^{-6}$ & 165,611 & 262,793 \\
MNIST & $10^{-4}$ & 38,060 & 159,970 \\
MNIST & $10^{-3}$ & 7,260 & 53,607 \\
\bottomrule\end{tabular}
\end{table}

The projected discrepancy is a measure of how much the denominator changes when we replace $G$ by $D$ in the selected directions. From its value, however, it is not possible to tell whether the replacement changes the scale or the relative curvature in different directions. For this reason, we employ the evaluation from Table~\ref{tab:matched_controls} for all three CIFAR-10 MADs at $k=24$. In this evaluation, we use the same checkpoint, retained basis, Hessian numerator and ridge for each comparison within a seed.

Let $U$ be an orthonormal retained basis, $w=Uy$ be a lifted Ritz vector, and $r=Hw-\mu(M+\rho I)w$ its ambient residual, where $M=G$, $D$ or $bD$. The Galerkin equation gives $U^\top r=0$ in exact arithmetic but it leaves $(I-UU^\top)r$ unconstrained. Thus, the projected eigenvalues can cluster close to one when the quadratic forms agree within the subspace, even though the corresponding operators may act very differently outside this subspace on the same retained directions. Furthermore, the ambient residual can be used to test the accuracy of a single lifted eigenpair. In Table~\ref{tab:matched_ritz} we have reported the normalized ambient residuals for all 24 modes of the full, diagonal, and scale-matched diagonal pencils. In the rerun, we verified the three checkpoint hashes and also verified the per-seed MAD to be within $4\times 10^{-5}$ of the archived value up to six decimal places. The maximum ambient residual of the full pencil was less than $0.083$ in all seeds. The median ambient residual per seed was in the interval from $0.498$ to $0.530$ for the diagonal pencil. The reported MAD of $161.93$ is a measure of the eigenvalues of the projected pencil. However, it's noteworthy to mention that the reported ambient residuals do not allow us to interpret this number as the mean deviation of eigenvalues of the ambient pencil.

\begin{figure}[htbp]
    \centering
    \includegraphics[width=0.85\linewidth]{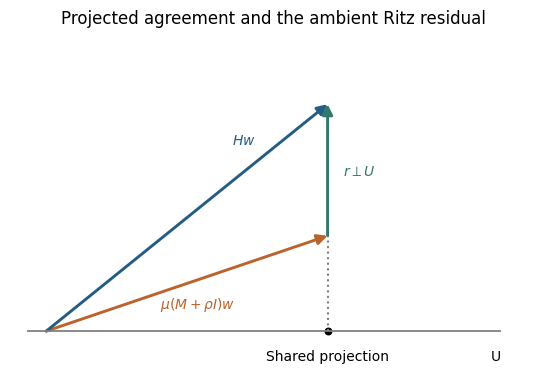}
    \caption{Two-dimensional cross-section of the ambient Ritz residual. The horizontal axis represents a direction in the retained subspace spanned by $U$. The vectors $Hw$ and $\mu(M+\rho I)w$ have the same projection onto that subspace. The arrow joining their tips is the residual $r=Hw-\mu(M+\rho I)w$, which is orthogonal to the retained subspace because $U^\top r=0$.}
    \label{fig:ambient_ritz_residual}
\end{figure}

Figure~\ref{fig:ambient_ritz_residual} illustrates why a lifted Ritz pair can have a nonzero ambient residual even when it satisfies the projected eigenvalue equation.

\begin{table*}[!t]
\centering
\scriptsize
\caption{Full-versus-diagonal Fisher comparisons on fixed pools of $N=2048$. The paired evaluation repeated only the two MAD measurements reported here for CIFAR-10 at $k=24$. Both discrepancy columns for that row, the CIFAR-10 $k=12$ row, and all MNIST rows come from the earlier operator evaluations.}
\label{tab:results_full_diag}

\resizebox{\textwidth}{!}{%
\begin{tabular}{@{}lrrrrrrr@{}}
\toprule
Dataset & Model & $k$ & $n$ &
$\Delta_{G,D}$ &
$\Delta^{(k)}_{G,D}$ &
Full MAD &
Diagonal MAD \\
\midrule

CIFAR-10 & TinyCNN & 12 & 3 &
$0.996066\pm 0.000592$ &
$0.995181\pm 0.000377$ &
$0.00851\pm 0.00078$ &
$176.38\pm 2.27$ \\

CIFAR-10 & TinyCNN & 24 & 3 &
$0.996066\pm 0.000592$ &
$0.994311\pm 0.000230$ &
$0.01392\pm 0.00056$ &
$161.93\pm 5.02$ \\

MNIST & MLP & 12 & 3 &
$0.999743\pm 0.000092$ &
$0.999653\pm 0.000013$ &
$0.00279\pm 0.00099$ &
$1653.58\pm 63.02$ \\

MNIST & MLP & 24 & 3 &
$0.999743\pm 0.000092$ &
$0.999604\pm 0.000016$ &
$0.00551\pm 0.00177$ &
$1229.98\pm 20.43$ \\

MNIST & MLP & 48 & 3 &
$0.999753\pm 0.000093$ &
$0.999552\pm 0.000017$ &
$0.01234\pm 0.00418$ &
$848.50\pm 30.81$ \\

MNIST & TinyCNN & 12 & 3 &
$0.999759\pm 0.000185$ &
$0.999434\pm 0.000046$ &
$0.00884\pm 0.00415$ &
$1009.66\pm 155.51$ \\

MNIST & TinyCNN & 24 & 3 &
$0.999759\pm 0.000185$ &
$0.999405\pm 0.000050$ &
$0.01940\pm 0.00733$ &
$794.55\pm 89.91$ \\

\bottomrule
\end{tabular}%
}

\par\vspace{2pt}
{\footnotesize
$\Delta_{G,D}=\|G-D\|_F/\|G\|_F$ is estimated with random probes.
$\Delta^{(k)}_{G,D}=\|Q_k^\top(G-D)Q_k\|_F/\|Q_k^\top GQ_k\|_F$.
MAD is the mean absolute deviation from one of the generalized eigenvalues in the retained projected subspace.
For CIFAR-10 at $k=24$, the two MAD columns use the paired control evaluation in Table~\ref{tab:matched_controls}.
The two $\Delta$ columns use the original operator evaluation.
The MLP $k=48$ MADs summarize training seeds 0, 1 and 2.
The MLP Ritz residuals reported in the text refer to seed 0.
For MLP seed 0, $r=12,24,48$ at the corresponding $k$.
Replicated summaries average the MAD computed at the retained rank of each run.
}

\end{table*}

Without ridge regularization, replacing $D$ by $bD$ for $b>0$ won't result in a change of eigendirections but it does replace $\mu$ by $\mu/b$. Since $(\mu/b)bDw=\mu Dw$, both the residual vector and its normalization remain unchanged for the same lifted direction. However, with the fixed positive ridge that is used in our experiments, $bD+\rho I=b(D+(\rho/b)I)$, which implies a change in the effective ridge after scaling. In our results the within seed medians and maxima for $D$ and $bD$ differed by at most $5\times10^{-6}$ at the precision reported in Table~\ref{tab:matched_ritz}. We also did an assessment on the remaining directional mismatch using the relative Frobenius error $\|A-bE\|_F/\|A\|_F$.

For the diagonal projection, we retained an average fraction of 0.007475 for the full projected trace. When we fitted a scalar for each seed we reduced the mean MAD from 161.93 to 1.196 which is a 99.26\% decrease in the metric. However, it is important to note that most of the increase in raw MAD is sensitive to the scale of the denominator. The full Fisher had a mean MAD of 0.01392, while the scaled diagonal projection had a mean relative matrix error of 0.682. This means that the fitted scalar still leaves some differences in the direction of the matrices in this subspace. On a side note, the fit done here is in-sample. For each seed, the scalar is fitted to minimize the Frobenius error on the same matrices that are used to compute the scale-matched MAD. The reported reduction describes these checkpoints and does not estimate performance when transferring a scalar to another seed.

\begin{table}[!t]
\centering\small
\caption{Paired CIFAR-10 controls at retained rank 24 for each seed. MAD is the mean absolute deviation of generalized eigenvalues from one. Residuals are relative Frobenius norms.}
\label{tab:matched_controls}
\begin{tabular}{lrrrr}\toprule
Quantity & Seed 0 & Seed 1 & Seed 2 & Mean $\pm$ SD \\ \midrule
Full MAD & 0.01439 & 0.01406 & 0.01330 & $0.01392\pm 0.00056$ \\
Diagonal MAD & 167.73 & 158.96 & 159.09 & $161.93\pm 5.02$ \\
Scale-matched MAD & 1.331 & 1.200 & 1.058 & $1.196\pm 0.137$ \\
$\mathrm{tr}(E)/\mathrm{tr}(A)$ & 0.00762861 & 0.00762888 & 0.00716817 & $0.00747522\pm 0.00026591$ \\
Diagonal scale $b$ & 89.51 & 92.28 & 103.25 & $95.01\pm 7.27$ \\
Diagonal fit residual & 0.700 & 0.676 & 0.670 & $0.682\pm 0.016$ \\
Covariance scale $c$ & 0.957 & 0.899 & 0.957 & $0.938\pm 0.033$ \\
Covariance fit residual & 0.198 & 0.186 & 0.189 & $0.191\pm 0.006$ \\
\bottomrule\end{tabular}
\par\smallskip{\footnotesize The trace ratios are 0.00762861 for seed 0, 0.00762888 for seed 1 and 0.00716817 for seed 2. The mean and sample SD were computed before rounding.}
\end{table}

\begin{table}[!t]
\centering\small
\caption{Normalized ambient Ritz residuals for the paired CIFAR-10 comparison at $k=24$. Each entry gives the median and maximum over the 24 modes of one pencil on one checkpoint.}
\label{tab:matched_ritz}
\begin{tabular}{lccc}\toprule
Denominator & Seed 0 & Seed 1 & Seed 2 \\ \midrule
Full Fisher & 0.050891 / 0.067953 & 0.046894 / 0.078698 & 0.049025 / 0.082541 \\
Diagonal Fisher & 0.497572 / 0.674097 & 0.514178 / 0.701864 & 0.530132 / 0.663441 \\
Scale-matched diagonal ($bD$) & 0.497574 / 0.674102 & 0.514181 / 0.701868 & 0.530128 / 0.663443 \\
\bottomrule\end{tabular}
\end{table}

We worked with the observed label gradients to define the projected empirical Fisher $F_{\mathrm{emp},U}=N^{-1}\sum_i g_i g_i^\top$. The centred version $S=F_{\mathrm{emp},U}-\bar g\bar g^\top$ is the clean-pool covariance. Our reference $A=U^\top G U$ uses the model Fisher that is computed by summing over all ten possible labels that were weighted by their predicted probabilities.  Thus, the class sum evaluates the same expectation over labels that Monte Carlo sampling would estimate when computing the model Fisher. We are fitting $S\approx cA$ in order to test the projected covariance assumption on these fixed inputs. We find a scale factor of $0.938\pm0.033$, and a relative residual of $0.191\pm0.006$ in the same projected space. This measures the departure from the proportionality between the projected gradient covariance and the model Fisher using all entries of the projected matrices. However, the two projected matrices are not exactly proportional on these data pools. The value of the residual does not establish as to how well the approximation holds in other directions or even how accurately it describes gradient noise during augmented training.

For the seed-0 reference MNIST MLP, the largest checked regularized ambient residuals were $0.543565$ at $k=12$, $0.681790$ at $k=24$ and $0.884520$ at $k=48$. The corresponding single-checkpoint validations for the TinyCNN at $k=12$ and $24$ were $0.695788$ and $0.656647$ for MNIST, and $0.655993$ and $0.666277$ for CIFAR-10 and in all of them the maxima were pooled over selected modes from both pencils. For the CIFAR-10 validation at $k=24$, the full-pencil MAD was 0.01542 for the one checkpoint, and the pooled maximum of 0.666277 comes only from that validation. Table~\ref{tab:matched_ritz} contains the pencil-specific results for the three headline checkpoints. The TinyCNN validations were run to $k=96$. For the checked modes of the full-Fisher pencil at $k=96$, the largest normalized ambient residual was 0.772397 for MNIST and 0.305792 for CIFAR-10. The pooled maxima of 0.863110 for MNIST and 0.789056 for CIFAR10 occurred in the diagonal pencil. In our study we have highlighted that these projected eigenvalues should be treated as subspace diagnostics rather than an evidence for the convergence of the eigenpairs of the global pairs.

\begin{table}[!t]
\centering
\scriptsize
\caption{Extended, single-checkpoint TinyCNN validation. The seed-0 models have fingerprints \texttt{36af24f459598e49} (MNIST) and \texttt{b05a16eae1388db9} (CIFAR-10).}
\label{tab:extended_tinycnn}
\begin{tabular}{lrrrrrrrr}
\toprule
Dataset & $k$ & $\Delta^{(k)}_{G,D}$ & Full MAD & Diagonal MAD & $\mu_{\min}$ & $\mu_{\max}$ & Retained rank & \shortstack{Max checked\\residual} \\
\midrule
MNIST & 48 & 0.999420 & 0.03361 & 625.93 & 0.6806 & 1.3204 & 48 & 0.8628 \\
MNIST & 96 & 0.999404 & 0.07414 & 419.98 & 0.4192 & 1.9961 & 93 & 0.8631 \\
CIFAR-10 & 48 & 0.994349 & 0.02797 & 135.31 & 0.8781 & 1.0966 & 48 & 0.7265 \\
CIFAR-10 & 96 & 0.993914 & 0.03794 & 115.17 & 0.8140 & 1.1913 & 95 & 0.7891 \\
\bottomrule
\end{tabular}%
\par\vspace{2pt}{\footnotesize Each $k$ uses the first $k$ vectors of the seed-12 Fisher--Krylov basis. We retain eigenvectors of $G_k$ with eigenvalues above $\max(10^{-15},10^{-4}\lambda_{\max}(G_k))$. At $k=96$, this gives 93 modes on MNIST and 95 on CIFAR-10. $\mu_{\min}$ and $\mu_{\max}$ refer to eigenvalues of the full-Fisher projected pencil. The final column pools the normalized ambient residuals over the smallest, middle and largest retained Ritz modes of both pencils and reports their maximum.}
\end{table}

At $k=96$ the retained full-pencil MNIST eigenvalues ranged from 0.4192 to 1.9961 (Table~\ref{tab:extended_tinycnn}). While this finite projected spectrum shows directional variation, it does not provide a test of uniform isotropy along the increasing-dimensional sequence in Corollary~\ref{cor:flat}. The independent-basis control measures the effect of direction selection. On the single CIFAR-10 TinyCNN checkpoint at $k=24$ the Fisher-selected basis gave us full and diagonal MAD values of 0.01542 and 179.26. Furthermore, on the same checkpoint the Gaussian orthonormal bases gave 0.07385 and 0.22064 at seed 41, and 0.07659 and 0.23021 at seed 59. All these three comparisons used the same cutoff and ridge rules. It is to note that the diagonalization increased the deviation in each basis but the size of the increase depended strongly on which directions were examined. The seeds in this control index bases on one model.

Across the three matched CIFAR-10 checkpoints the diagonal to full MAD ratio was in the range of $3.37$--$4.13$ for the two Gaussian bases of each checkpoint (Table~\ref{tab:matched_gaussian}), compared to the roughly $11,300$--$12,000$ for the Fisher-selected subspace in each of the checkpoints at the same $k$ (Table~\ref{tab:matched_controls}). The mean MAD for the full Fisher in the six CIFAR-10 Gaussian controls was $0.0684$ (from 0.0636 to 0.0734), approximately 4.9 times the mean MAD for the Fisher-selected subspaces, which was $0.01392$. Thus, even with the full Fisher, the proximity of the projected generalized eigenvalues to one depends on the retained directions. For the MNIST MLP at $k=24$, the mean MADs (averaged across the three training seeds) in the Fisher-selected subspaces differed by a factor of $1229.98/0.00551 \approx 223,000$ (Table~\ref{tab:results_full_diag}). On the same MNIST checkpoints, the within-subspace diagonal-to-full MAD ratio was in the range $3.23$--$8.44$ for Gaussian bases. The two seeds for the basis correspond to two measurements on the same trained model.

\begin{table}[!t]
\centering\small
\caption{Gaussian-subspace controls on the MNIST MLP and CIFAR-10 TinyCNN checkpoints. All runs retained 24 directions. The ratio is diagonal MAD divided by full-Fisher MAD within the same subspace.}
\label{tab:matched_gaussian}
\begin{tabular}{lrrrrr}\toprule
Dataset & Training seed & Basis seed & Full MAD & Diagonal MAD & Ratio \\ \midrule
MNIST & 0 & 41 & 0.188297 & 0.607766 & 3.227695 \\
MNIST & 0 & 59 & 0.181339 & 0.702220 & 3.872429 \\
MNIST & 1 & 41 & 0.117352 & 0.673364 & 5.737980 \\
MNIST & 1 & 59 & 0.127543 & 0.587891 & 4.609360 \\
MNIST & 2 & 41 & 0.073058 & 0.616625 & 8.440199 \\
MNIST & 2 & 59 & 0.072521 & 0.561916 & 7.748268 \\
CIFAR-10 & 0 & 41 & 0.067042 & 0.273229 & 4.075480 \\
CIFAR-10 & 0 & 59 & 0.068064 & 0.256869 & 3.773937 \\
CIFAR-10 & 1 & 41 & 0.071332 & 0.240556 & 3.372332 \\
CIFAR-10 & 1 & 59 & 0.063593 & 0.231172 & 3.635146 \\
CIFAR-10 & 2 & 41 & 0.066851 & 0.276048 & 4.129265 \\
CIFAR-10 & 2 & 59 & 0.073367 & 0.270305 & 3.684272 \\
\bottomrule
\end{tabular}
\end{table}

\section{Limitations and Future Work}
The local diffusion model requires that the Hessian is positive definite in the space of the dynamics. As such it has limited applicability to model parameter symmetries, nonstationarity of the final iterates and checkpoints with small Fisher eigenvalues. We would directly test the ability of the model to pick basins of attraction by computing plain-SGD trajectories and also testing for local stationarity and the fraction of time spent in different basins of attraction. It may be beneficial to use equal numbers of updates as well as epochs to disentangle batch size effects from optimization.
In our replicated experiments we used three different training seeds and in the alternative learning rates, one. We have fixed input pools and thus operators for our comparisons. It would be interesting to repeat our operator comparisons for different input pools and different subspaces to see how much our results depend on these two sources of variability. By saving the Fisher diagonal or even the exact sums over the damping grid, we could calibrate more precisely at each checkpoint. It would also be interesting to see how much of our comparison of the diagonal survives for activations with nonzero second derivative. In order to extend the generalization analysis, we will need to work with a loss with a tail that can be controlled or use a bounded surrogate and deal with the singular Fisher explicitly.
\section{Conclusion}
Given the assumptions of the local diffusion model, the stationary covariance is a solution to a Lyapunov equation. Assuming the Hessian and the Fisher commute, and the noise is exactly proportional to the Fisher, the determinant of the generalized curvature appears in the local Gaussian volume factor. Our trace-based comparison assumes asymptotic isotropy, equal local noise scales, and $o(d)$ contributions from both the log peak-height ratio and the approximation errors. We find that the exact diagonal statistic is more easily interpretable for the neural networks we have studied, where masking simply counts active coordinates and damping weights the coordinates by their Fisher entries. By making this reference available, we have found errors that would otherwise be masked by a nearly-correct Hessian trace or moving a noisy estimate around by rescaling. We were able to fit a scalar in each Fisher-selected subspace with a mean diagonal MAD of $1.196$ from $161.93$ on our three CIFAR-10 matched checkpoints (as compared to $0.0139$ for the full Fisher), doing the fits in-sample, and a mean relative matrix error of $0.682$. The ratio between the diagonal and full MAD is between about $11300$ and $12000$ in Fisher selected subspaces, and between $3.37$ and $4.13$ in Gaussian subspaces for the same checkpoints. The discrepancy therefore depends on the subspace considered.

\section*{Declarations}
\paragraph{Funding} The authors received no funding for this work.
\paragraph{Competing interests} The authors declare no competing interests.
\paragraph{Data availability} The experiments use the public MNIST and CIFAR-10 training and test splits. Section~\ref{sec:methods} specifies the input pools and evaluation transforms.
\paragraph{Code availability} The authors will share all code used in the study, including the full training and analysis notebooks with their recorded results.

\bibliographystyle{sn-mathphys-num}
\bibliography{references}

\end{document}